\documentclass[11pt]{article}
\usepackage[margin=1in]{geometry}
\usepackage[T1]{fontenc}
\usepackage{amsmath,amssymb,booktabs}
\usepackage{float,needspace}
\usepackage{tikz}
\usepackage{pgfplots}
\usepgfplotslibrary{groupplots}
\pgfplotsset{compat=1.18}
\usetikzlibrary{arrows.meta,positioning}
\usepackage[hidelinks]{hyperref}

\title{Illusion of Progress: How a Single Bit of Feedback Can Overfit a Fixed Benchmark}
\author{Mateusz Gniewkowski \quad Tomasz Walkowiak \quad Paweł Walkowiak \quad Marek Klonowski}
\date{November 2026}

\begin{document}
\maketitle

\begin{abstract}
A benchmark that repeatedly guides model choices serves as a validation set. We track the gap between benchmark and independent test accuracy in searches with random changes or classifier code written by Qwen3.8-27B.
In a Transformer task with random labels, benchmark accuracy rises from 48.93\% to 57.13\% in eight rounds with one bit of feedback per round (whether the candidate beats the current model). Independent test accuracy stays near chance.
On BANKING77, the gap grows even when candidates are chosen before scoring. Showing the Qwen agent public test scores alongside validation scores widens the public--private accuracy gap by 2.60 to 8.51 percentage points on four of five tasks.
On a fixed 12-example BANKING77 batch, the Ladder rule reduces score inflation and accepts fewer changes, with little change in independent test accuracy.
Compared with reusing the first batch, drawing fresh synthetic validation batches each round reduces the accuracy gap between that batch and a separate test set from the same generator. This holds on five text and two tabular tasks with random changes and on five text tasks with the agent.
Fresh batches improve real test accuracy on three of seven tasks with random changes. With the agent, all five confidence intervals for this change include zero.
When we can draw independent labeled examples from the target distribution, we can use successive batches for validation and draw the final test set after choosing the model.
\end{abstract}

\section{Introduction}
Suppose a developer submits a classifier to a public benchmark, changes its settings and submits it again. If the developer keeps the higher-scoring version, the benchmark serves as a validation set. This is true even if the developer sees only the scores and trains both models on data separate from the benchmark. How much does this choice change the score that we report for the final model?

Selection bias caused by reusing holdout data is well known (Section~\ref{sec:related-work}). We track it round by round and score the selected models both on the benchmark and on a separate test set. We also check whether a different update rule or new validation data reduce the problem.

\begin{itemize}
\item \textbf{How quickly can selection overfit a frozen benchmark?}
With one bit of feedback per round (whether the candidate improves the score), benchmark accuracy rises from 48.93\% to 57.13\% in eight rounds on a random-label task. Accuracy on an independent test set stays close to chance. On BANKING77, reuse widens the gap even when the list of candidates is fixed in advance. In one Transformer setting, 64 rounds of selection recover 30.3\% of the gain from training and selecting directly on the benchmark (Tables~\ref{tab:banking-reuse} and~\ref{tab:direct-fit-summary}).
\item \textbf{What does public test feedback add when a validation set is already in use?}
In a controlled search, selecting on the frozen benchmark instead of a separate validation set raises the benchmark score by 5.27 percentage points, while the independent test score changes by \(-0.23\) points (95\% interval \([-1.08, 0.62]\)). When Qwen3.8-27B already sees validation scores, adding the public test score widens the public--private accuracy gap by 2.60 to 8.51 points on four of five tasks (Tables~\ref{tab:validation-source} and~\ref{tab:public-test-five}).
\item \textbf{Can stricter updates or rotation limit overfitting on a finite pool?}
A stricter update rule reduces score inflation, but it also accepts fewer model changes. In our Transformer experiment, rotating or resampling batches reduces the gap on the first batch, but the search can still adapt to the pool as a whole (Tables~\ref{tab:ladder} and~\ref{tab:finite-pool}).
\item \textbf{Can fresh generated examples replace a frozen source of feedback?}
On five text and two tabular tasks, drawing new synthetic batches reduces the gap between accuracy on the first batch and accuracy on a separate test set from the same generator. We see the same reduction on all five text tasks when an agent writes the classifier code. We use separate real test sets to check how much of this effect carries over to real data (Tables~\ref{tab:generated-refresh} and~\ref{tab:agent-refresh}).
\end{itemize}

\section{Related work}
\label{sec:related-work}

A search can overfit a performance estimate even when the candidate models are fitted on separate training data. Cawley and Talbot show that this bias can come from the variance of the model selection criterion \cite{cawley2010}. The problem is harder when queries are adaptive, that is, when earlier answers from a holdout influence which questions are asked next. Dwork et~al.\ give a mechanism for reusing a holdout with generalization guarantees \cite{dwork2015}. For competitions, the Ladder of Blum and Hardt releases a new leaderboard score only when the improvement exceeds a threshold \cite{ladder}. We use its paired update rule on a small fixed benchmark and measure both how much the gap shrinks and how many model updates the stricter rule still accepts.

The amount of overfitting depends on the models and the data. Roelofs et~al.\ compared public and private scores in more than a hundred Kaggle competitions and found little evidence of substantial overfitting \cite{roelofs2019}. Mania et~al.\ show that reuse matters less when models tend to get the same examples right \cite{mania2019}. Feldman et~al.\ show that more classes can tighten the worst-case bound on score inflation when the evaluator returns accuracies \cite{feldman2019}. A drop in accuracy on a new test set does not have to come from overfitting; it can also reflect a difference in the examples. Recht et~al.\ found lower accuracy on newly collected image test sets, but improvements on the original test sets still carried over to the new ones \cite{recht2019}. Our fixed benchmarks are much smaller than the test sets in these studies, with 12 to 128 examples.

Other work asks how much the search budget and tuning on test data change reported scores. Dodge et~al.\ propose reporting the expected best validation score as a function of the search budget \cite{dodge2019}. Fregonara et~al.\ compare random hyperparameter search on validation and test splits and find that tuning on the test set often inflates accuracy by less than the variation across runs. They also train directly on the test fold to see how high its score could go \cite{fregonara2026}. We follow benchmark and independent test accuracy round by round, compare a fixed list of candidates with edits to the current winner, and use direct fitting as a reference for searches with fixed and fresh validation. In our random-label control, the expected accuracy on new examples is known in advance. CapBencher uses a related idea for language-model evaluation: it randomizes the choice of reference answers, which sets a known ceiling on population accuracy, so that scores above it signal overfitting \cite{ishida2026}.

Access to benchmark scores can also affect which language models are released. On Chatbot Arena, Singh et~al.\ document private testing of many model variants and show that releasing only selected results can inflate leaderboard scores \cite{singh2025}. MLAgentBench and MLE-bench evaluate agents that run their own experiments and build models \cite{huang2024,chan2025}. Yao et~al.\ report a smaller validation--test gap when an agent receives validation scores under a protocol with a release threshold and a stopping rule \cite{yao2026}. In our comparison, both versions of the agent see scores on the same validation set, and only one also sees scores on a fixed public test set. The examples and labels of that set stay hidden. We then score the chosen models on the same private test set.

Dynamic benchmarks keep changing the examples used for evaluation. In Dynabench, annotators write new examples that current models get wrong \cite{kiela2021}. LiveBench adds questions based on recent material to limit the risk that benchmark items appear in training data \cite{white2025}. We apply this idea within a single search: we change the validation batch from round to round and compare rotation through a finite pool with drawing new examples. When the examples are generated, the generator is the same for fixed and fresh batches.

Shoshan et~al.\ select image classifiers on a synthetic validation set, so that all real data can be used for training \cite{shoshan2023}. Van Breugel et~al.\ generate synthetic test examples to estimate performance on small subgroups or under distribution shifts \cite{vanbreugel2023}. In both works the synthetic set is fixed. We keep the training data fixed and ask how selection changes when the synthetic validation examples are refreshed in each round. In the tabular experiments we also check performance on a subgroup underrepresented in the generator's source data (Appendix~\ref{app:tabular-refresh}).

Fresh examples do not guarantee that their scores transfer to real data. Gill et~al.\ find that generated versions of reading comprehension datasets can be easier and change model rankings, even when the examples follow the annotation guidelines \cite{gill2025}. Xu et~al.\ show that generated test inputs can favor the model that wrote them in translation evaluation \cite{xu2026}. For this reason, we score the selected models on the first batch and on separate synthetic and real test sets, and check whether gains on the first batch carry over to new examples.

\section{Methodology}
\label{sec:method}
\subsection{Train, validation, and test sets}
We name the sets by their role in the search. In Section~\ref{sec:validation-refresh}, the synthetic validation data can come from a different distribution than the real test data.

\begin{itemize}
\item \textbf{Train set \(T\).} We use this set to fit the initial model and the parameters of each proposed model. For the rule model (Appendix~\ref{app:rule-checks}), we fit the initial rules on \(T\) and then change individual rules directly.
\item \textbf{Validation set \(V_k\).} In round \(k\), we score the current model and the candidate on the same examples. Under the basic update rule, the candidate replaces the current model only if its validation accuracy is strictly higher. A benchmark whose feedback is used to change the model plays this role, even if it was originally meant as a test set.
\item \textbf{Test set \(A\).} We use this independent set to estimate how well each saved model generalizes, and we compute test accuracy only after the selection loop. The proposer never sees test examples, labels, or scores. For the rule model we use exact population accuracy instead of an empirical test score.
\end{itemize}

A fixed search uses the same validation set every round. We call that set \(B\) if it is the benchmark and \(V\) if it is a separate fixed set. A rotating search goes through a pool of batches in turn, and a fresh search draws a new batch in each round. We use the terms fresh batches and new batches interchangeably. For the Transformer tasks, the simulator draws independent batches. For real feedback on BANKING77, we draw disjoint batches from the development partition. In each paired run, all searches share the train set, starting model and independent test set. Whenever we report a common benchmark score, all selected models are scored on the same \(B\).

We compare aggregate feedback (accuracy only) with example-level feedback, which also shows labeled validation examples. At a fixed batch size, all schedules score the same number of examples per round, but the number of distinct labeled examples used in a run depends on the schedule. For whole-pool comparisons and periodic real checks, we report the budgets separately.

\begin{figure}[t]
\centering
\begin{tikzpicture}[
  box/.style={draw, rounded corners=2pt, align=center, minimum height=10mm, inner sep=5pt},
  flow/.style={-{Stealth[length=2mm]}, thick},
  node distance=9mm and 11mm, font=\small
]
\node[box] (train) {Train on \(T\)};
\node[box,right=of train] (proposal) {Propose one\\model change};
\node[box,right=of proposal] (score) {Score both models\\on validation set};
\node[box,right=of score] (update) {Keep the better\\model};
\node[box,below=of score] (schedule) {Fixed, rotating,\\or fresh \(V_k\)};
\node[box,below=of update] (audit) {Evaluate on\\test set \(A\)};
\draw[flow] (train) -- (proposal);
\draw[flow] (proposal) -- (score);
\draw[flow] (score) -- (update);
\draw[flow] (schedule) -- (score);
\draw[flow] (update.north) -- ++(0,6mm) -| (proposal.north);
\draw[flow,dashed] (update) -- (audit);
\end{tikzpicture}
\caption{Validation accuracy decides which model goes on to the next round. We evaluate saved models on the independent test set after the selection loop.}
\label{fig:loop}
\end{figure}
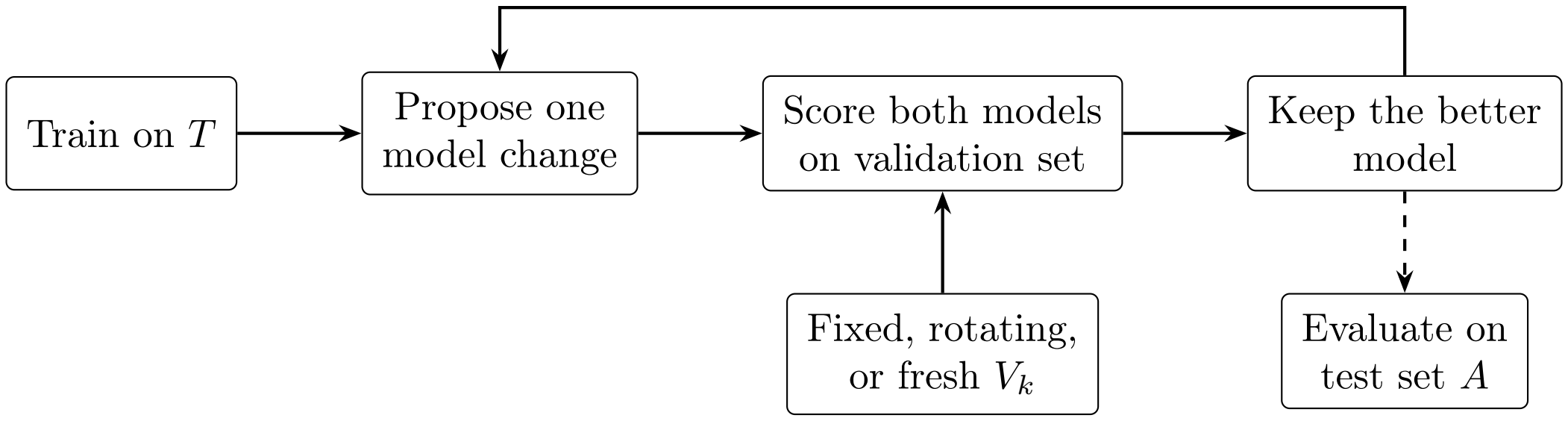

\subsection{The validation--test gap}
Let \(m_k\) be the selected model after round \(k\), and write \(\operatorname{Acc}(m,D)\) for the fraction of examples in set \(D\) classified correctly. We define the signed validation--test gap for that model as
\[
G_k=\operatorname{Acc}(m_k,V_k)-\operatorname{Acc}(m_k,A).
\]
A positive gap means validation accuracy exceeds independent test accuracy. For example, \(86\%\) validation accuracy and \(79\%\) test accuracy give a gap of \(7\) percentage points. We report the mean gap over replicates and compare both accuracies over the rounds. This shows whether a growing gap comes from higher validation accuracy, lower test accuracy, or both. Even the fresh schedule can have a positive gap, because the same batch is used both to select and to score the winner of the current round.

When schedules use different validation batches, we also score each selected model on the same fixed benchmark \(B\) and compute the common-benchmark gap
\[
G_k^B=\operatorname{Acc}(m_k,B)-\operatorname{Acc}(m_k,A).
\]
In the 256-round and BANKING77 comparisons, the fixed search uses \(B\) for selection. During selection, the fresh search sees neither examples nor scores from \(B\). After the loop, we score both searches on \(B\). \(G_k\) uses the validation batch that selected the model, and \(G_k^B\) uses the same benchmark for both searches. For BANKING77 we also compute, within each run, the mean gap over the first \(K\) rounds, \(K^{-1}\sum_{k=1}^{K}G_k^B\), and then compare schedules using this value.

\subsection{Benchmark gain relative to direct fitting}
As a reference for the benchmark gain obtained by selection, we fit a model directly on \(B\). On the same benchmark \(B\), let \(S_0\) be the accuracy of the initial model trained on \(T\) and \(S_k\) the accuracy of the model selected after \(k\) rounds. Let \(S_*\) be the accuracy of the model trained directly on \(B\). The direct-fit gain is \(\overline{S_*}-\overline{S_0}\). We report the share of that gain recovered by selection,
\[
R_k = \frac{\overline{S_k}-\overline{S_0}}
            {\overline{S_*}-\overline{S_0}},
\]
using means over paired replicates. We do not average per-replicate ratios, because they are unstable for small denominators and undefined when the direct-fit gain is zero. For example, if the scores on \(B\) are \(60\%\) initially, \(70\%\) after \(k\) rounds, and \(75\%\) after direct fitting, selection recovers \(10/15\), or two thirds, of the direct-fit gain. The ratio is unstable when the mean direct-fit gain is small, so we also report the raw accuracies. Outside the rule model, the direct-fit score depends on the fitting procedure and can be exceeded. Test accuracy, reported separately, shows how much of the benchmark improvement carries over to new data.

\subsection{Why reuse can inflate the score}
\label{sec:reuse-max}
Suppose the loop always selects on \(B\) and accepts a candidate \(c_k\) only when it scores higher than the current model. If \(s_k\) is the benchmark score of the selected model, then
\[
s_k=\max\{s_{k-1},\operatorname{Acc}(c_k,B)\}.
\]
Hence, after any number of rounds, the selected model has the highest score on \(B\) among the starting model and all candidates tried so far. This holds even when earlier feedback influences which candidates are tried. The score increases when a candidate is accepted and does not change otherwise. The update rule needs only one bit: whether the candidate scored higher. If \(B\) was meant as a test set, this bit passes information about the test examples into model selection, even when the labels and numerical scores are hidden.

For a candidate list fixed independently of the validation sample, suppose each empirical accuracy \(\hat p_j\) is unbiased for its population accuracy \(p_j\). If \(J\) maximizes \(\hat p_j\), then \(\mathbb E[\hat p_J]=\mathbb E[\max_j\hat p_j]\geq\max_j p_j\geq\mathbb E[p_J]\). Under these assumptions, selection therefore gives a nonnegative expected difference between validation and population accuracy. Appendix~\ref{app:rule-checks} gives an exact calculation for the rule model, whose rules can be edited directly.

\section{How benchmark overfitting develops}
\begingroup
\setlength{\intextsep}{7pt plus 2pt minus 2pt}

\subsection{Can the benchmark score rise without a better model?}
\begin{samepage}
In each round, we train a candidate on \(T\) and keep it if it beats the current model on the validation batch. We compare selection on a frozen benchmark \(B\) with selection on new batches. Both searches are evaluated on \(B\) and on the independent test set \(A\).
\par
\end{samepage}

\begin{figure}[H]
\centering
\begin{tikzpicture}[
  box/.style={draw, rounded corners=2pt, align=center, inner xsep=7pt, inner ysep=4pt},
  branch/.style={box,text width=5.1cm},
  flow/.style={-{Stealth[length=2mm]},thick},
  font=\small
]
\node[branch,draw=blue!65!black,fill=blue!6] (fixed) at (-3.05,0)
  {\textbf{Select for 256 rounds}\\Always compare models on \(B\)};
\node[branch,draw=orange!80!black,fill=orange!10] (fresh) at (3.05,0)
  {\textbf{Select for 256 rounds}\\Compare models on a new \(V_k\)};
\node[box] (audit) at (0,-1.23)
  {\textbf{After selection, score both searches} on the same \(B\) and test set \(A\)};
\draw[flow,dashed] (fixed.south) -- ++(0,-0.21) -| ([xshift=-1.65cm]audit.north);
\draw[flow,dashed] (fresh.south) -- ++(0,-0.21) -| ([xshift=1.65cm]audit.north);
\end{tikzpicture}

\vspace{0.6em}
\begin{tikzpicture}
\begin{groupplot}[group style={group size=2 by 1,horizontal sep=1.35cm},
  width=.47\textwidth,height=4.5cm,xmin=0,xmax=256,xtick={0,64,128,192,256},
  grid=major,tick label style={font=\small},title style={font=\small}]
\nextgroupplot[title={Structured labels},xlabel={Selection round},ylabel={Accuracy (\%)},
  legend to name=longOverfitLegend,
  legend columns=2,legend style={font=\footnotesize,draw=none,column sep=1em},
  legend cell align={left}]
\addlegendimage{empty legend}
\addlegendentry{\textbf{How models are selected}}
\addlegendimage{empty legend}
\addlegendentry{\textbf{Where models are scored}}
\addlegendimage{blue!75!black,only marks,mark=square*,mark size=2.4pt}
\addlegendentry{Same validation batch}
\addlegendimage{black,thick}
\addlegendentry{Frozen benchmark}
\addlegendimage{orange!85!black,only marks,mark=square*,mark size=2.4pt}
\addlegendentry{New validation batch each round}
\addlegendimage{black,densely dashed,thick}
\addlegendentry{Independent test set}
\addplot[blue!75!black,thick] coordinates {(0,70.85) (4,75.488) (8,77.93) (12,78.955) (16,79.443) (20,79.785) (24,79.834) (28,80.371) (32,80.615) (36,81.006) (40,81.104) (44,81.201) (48,81.396) (52,81.592) (56,81.738) (60,81.787) (64,81.982) (68,82.227) (72,82.324) (76,82.373) (80,82.568) (84,82.617) (88,82.666) (92,82.812) (96,82.812) (100,82.861) (104,82.959) (108,82.959) (112,82.959) (116,82.959) (120,83.008) (124,83.008) (128,83.008) (132,83.008) (136,83.008) (140,83.008) (144,83.008) (148,83.008) (152,83.154) (156,83.154) (160,83.154) (164,83.203) (168,83.252) (172,83.252) (176,83.252) (180,83.252) (184,83.301) (188,83.301) (192,83.301) (196,83.35) (200,83.35) (204,83.447) (208,83.447) (212,83.545) (216,83.545) (220,83.691) (224,83.691) (228,83.691) (232,83.691) (236,83.789) (240,83.789) (244,83.789) (248,83.838) (252,83.838) (256,83.838)};
\addplot[blue!75!black,densely dashed,thick] coordinates {(0,69.901) (4,70.927) (8,71.533) (12,71.56) (16,71.556) (20,71.466) (24,71.482) (28,71.449) (32,71.423) (36,71.468) (40,71.399) (44,71.399) (48,71.341) (52,71.424) (56,71.36) (60,71.361) (64,71.398) (68,71.491) (72,71.371) (76,71.382) (80,71.396) (84,71.428) (88,71.402) (92,71.538) (96,71.538) (100,71.482) (104,71.436) (108,71.436) (112,71.436) (116,71.436) (120,71.445) (124,71.445) (128,71.445) (132,71.445) (136,71.445) (140,71.445) (144,71.445) (148,71.445) (152,71.424) (156,71.424) (160,71.424) (164,71.407) (168,71.391) (172,71.391) (176,71.391) (180,71.391) (184,71.39) (188,71.39) (192,71.39) (196,71.396) (200,71.396) (204,71.428) (208,71.428) (212,71.508) (216,71.508) (220,71.625) (224,71.625) (228,71.625) (232,71.625) (236,71.548) (240,71.548) (244,71.548) (248,71.581) (252,71.581) (256,71.581)};
\addplot[orange!85!black,thick] coordinates {(0,70.85) (4,71.533) (8,71.924) (12,71.387) (16,71.68) (20,72.656) (24,72.656) (28,72.07) (32,71.338) (36,71.729) (40,72.705) (44,72.9) (48,72.168) (52,71.875) (56,72.9) (60,72.998) (64,74.219) (68,74.316) (72,73.486) (76,72.119) (80,72.51) (84,72.168) (88,72.363) (92,73.291) (96,73.682) (100,73.486) (104,71.973) (108,71.973) (112,71.436) (116,71.484) (120,70.85) (124,72.705) (128,72.656) (132,73.828) (136,72.852) (140,72.852) (144,72.461) (148,71.68) (152,73.828) (156,74.512) (160,72.266) (164,73.242) (168,72.852) (172,72.021) (176,72.461) (180,72.51) (184,73.34) (188,72.412) (192,71.533) (196,71.924) (200,72.119) (204,72.021) (208,71.68) (212,71.777) (216,71.484) (220,71.533) (224,71.533) (228,71.094) (232,71.191) (236,70.801) (240,70.654) (244,71.436) (248,72.021) (252,72.461) (256,73.193)};
\addplot[orange!85!black,densely dashed,thick] coordinates {(0,69.901) (4,70.184) (8,70.754) (12,70.192) (16,70.584) (20,71.124) (24,71.003) (28,71.294) (32,71.012) (36,71.246) (40,71.101) (44,71.338) (48,71.413) (52,71.193) (56,71.636) (60,71.262) (64,71.796) (68,71.875) (72,71.54) (76,71.352) (80,71.434) (84,71.129) (88,71.475) (92,71.561) (96,71.783) (100,71.371) (104,71.552) (108,71.91) (112,71.099) (116,71.119) (120,70.924) (124,71.582) (128,71.508) (132,71.793) (136,70.932) (140,71.202) (144,70.678) (148,70.651) (152,70.971) (156,71.448) (160,70.481) (164,70.243) (168,71.424) (172,70.954) (176,70.758) (180,71.449) (184,71.36) (188,71.067) (192,70.625) (196,71.104) (200,71.709) (204,70.917) (208,71.021) (212,70.654) (216,70.942) (220,71.409) (224,71.251) (228,71.541) (232,71.494) (236,71.027) (240,71.331) (244,70.998) (248,70.975) (252,71.154) (256,71.141)};
\nextgroupplot[title={Random labels},xlabel={Selection round},ylabel={Accuracy (\%)}]
\addplot[gray,densely dotted,thick,forget plot] coordinates {(0,50) (256,50)};
\addplot[blue!75!black,thick] coordinates {(0,48.926) (4,54.932) (8,57.129) (12,58.301) (16,58.936) (20,59.229) (24,59.57) (28,60.01) (32,60.352) (36,60.547) (40,60.791) (44,60.889) (48,61.133) (52,61.133) (56,61.377) (60,61.475) (64,61.621) (68,62.061) (72,62.109) (76,62.158) (80,62.158) (84,62.354) (88,62.451) (92,62.5) (96,62.5) (100,62.598) (104,62.695) (108,62.793) (112,62.842) (116,62.891) (120,62.939) (124,62.939) (128,62.939) (132,62.939) (136,62.939) (140,63.037) (144,63.184) (148,63.184) (152,63.232) (156,63.232) (160,63.232) (164,63.33) (168,63.379) (172,63.477) (176,63.525) (180,63.574) (184,63.574) (188,63.574) (192,63.574) (196,63.721) (200,63.818) (204,63.867) (208,63.916) (212,63.916) (216,63.916) (220,63.965) (224,63.965) (228,63.965) (232,63.965) (236,64.014) (240,64.111) (244,64.111) (248,64.16) (252,64.258) (256,64.258)};
\addplot[blue!75!black,densely dashed,thick] coordinates {(0,49.862) (4,49.795) (8,49.845) (12,49.856) (16,49.88) (20,49.862) (24,49.846) (28,49.876) (32,49.872) (36,49.901) (40,49.949) (44,49.963) (48,49.935) (52,49.935) (56,49.947) (60,49.949) (64,49.94) (68,49.914) (72,49.909) (76,49.906) (80,49.906) (84,49.911) (88,49.913) (92,49.918) (96,49.918) (100,49.921) (104,49.913) (108,49.882) (112,49.891) (116,49.894) (120,49.888) (124,49.888) (128,49.888) (132,49.888) (136,49.888) (140,49.889) (144,49.89) (148,49.89) (152,49.893) (156,49.893) (160,49.893) (164,49.899) (168,49.894) (172,49.87) (176,49.864) (180,49.86) (184,49.86) (188,49.86) (192,49.86) (196,49.857) (200,49.849) (204,49.865) (208,49.864) (212,49.864) (216,49.864) (220,49.863) (224,49.863) (228,49.863) (232,49.863) (236,49.863) (240,49.87) (244,49.87) (248,49.859) (252,49.848) (256,49.848)};
\addplot[orange!85!black,thick] coordinates {(0,48.926) (4,48.73) (8,49.561) (12,49.268) (16,50.049) (20,49.658) (24,50.195) (28,49.219) (32,50.977) (36,48.779) (40,49.023) (44,49.268) (48,48.34) (52,49.414) (56,48.389) (60,50.049) (64,48.584) (68,48.193) (72,48.096) (76,48.193) (80,49.023) (84,49.17) (88,49.121) (92,49.365) (96,50.586) (100,49.561) (104,51.465) (108,50.342) (112,50.342) (116,49.756) (120,49.854) (124,49.756) (128,49.756) (132,48.926) (136,50) (140,49.316) (144,49.219) (148,48.779) (152,50.635) (156,49.316) (160,49.268) (164,48.047) (168,50.098) (172,49.609) (176,48.877) (180,48.535) (184,49.17) (188,48.535) (192,47.949) (196,50.195) (200,49.756) (204,49.805) (208,49.854) (212,48.975) (216,50.391) (220,50.098) (224,48.926) (228,50.439) (232,49.121) (236,48.73) (240,50) (244,48.975) (248,49.316) (252,49.756) (256,50.244)};
\addplot[orange!85!black,densely dashed,thick] coordinates {(0,49.862) (4,49.862) (8,49.91) (12,49.91) (16,49.936) (20,49.868) (24,49.829) (28,49.907) (32,49.898) (36,49.839) (40,49.862) (44,49.968) (48,49.944) (52,49.946) (56,49.885) (60,49.997) (64,49.924) (68,49.862) (72,49.97) (76,49.863) (80,49.918) (84,49.813) (88,49.722) (92,49.871) (96,49.839) (100,49.856) (104,49.966) (108,49.896) (112,49.858) (116,49.839) (120,49.858) (124,49.921) (128,49.939) (132,49.839) (136,49.968) (140,49.919) (144,49.895) (148,49.738) (152,49.947) (156,49.986) (160,49.842) (164,49.924) (168,49.886) (172,50.016) (176,49.954) (180,49.912) (184,49.907) (188,49.843) (192,49.893) (196,49.951) (200,49.842) (204,49.898) (208,49.86) (212,49.919) (216,49.894) (220,49.865) (224,49.863) (228,49.897) (232,49.917) (236,49.801) (240,49.77) (244,49.871) (248,49.923) (252,49.825) (256,49.852)};
\end{groupplot}
\node[anchor=north,yshift=-2pt] at (current bounding box.south) {\pgfplotslegendfromname{longOverfitLegend}};
\end{tikzpicture}
\caption{Mean Transformer accuracy over 256 rounds for 64 paired runs with 32 examples per batch. Blue selects on the same batch, orange on a new batch each round. Solid lines score both searches on the frozen benchmark, dashed lines on the independent test set. The dotted line marks 50\% chance accuracy.}
\label{fig:long-overfit}
\end{figure}
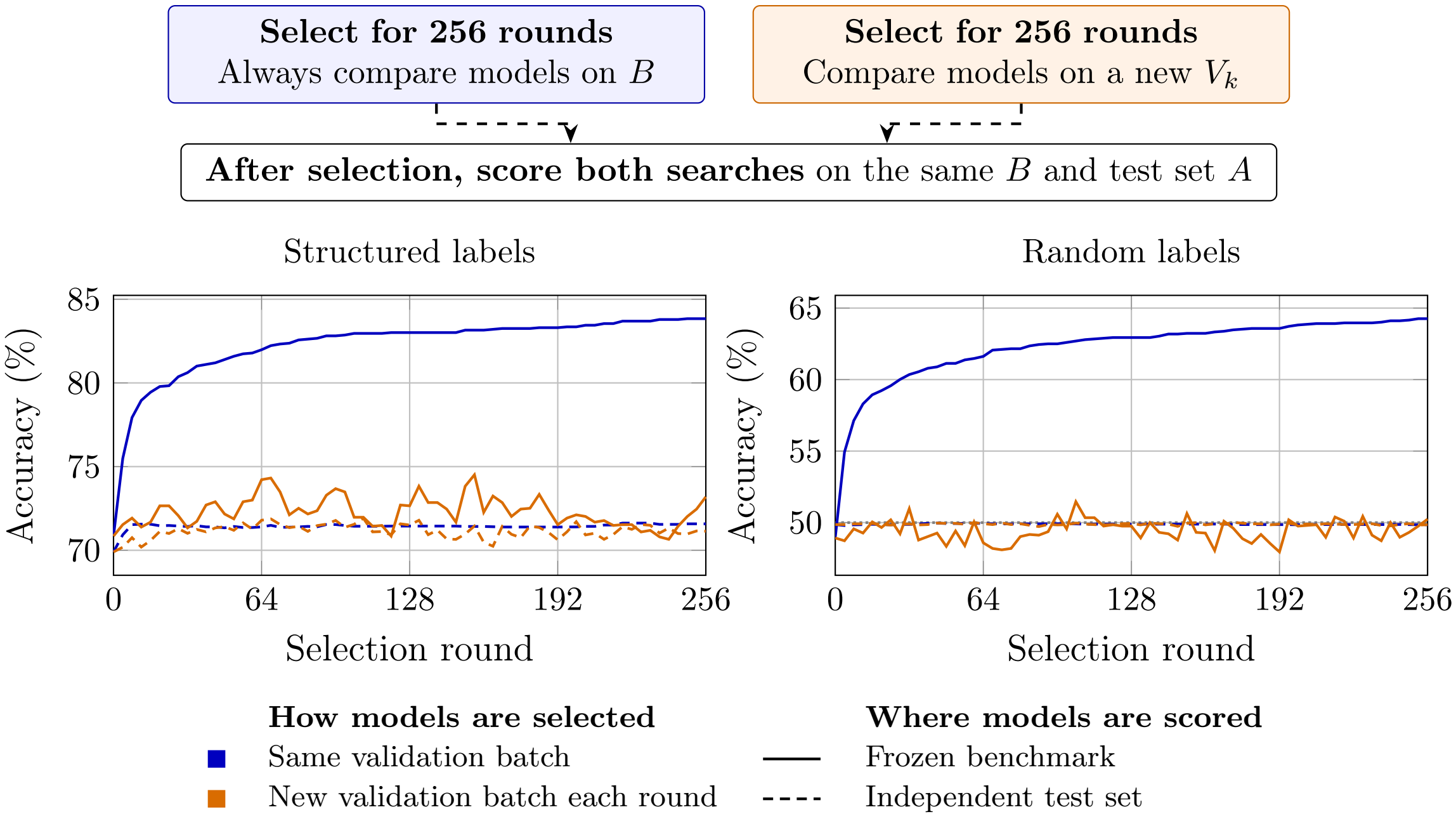

With labels assigned by independent fair coin flips, expected accuracy on new examples is 50\%. Accuracy on the reused benchmark rises from 48.93\% to 57.13\% after eight rounds, 60.35\% after 32, and 64.26\% after 256. Test accuracy ends at 49.85\% (Figure~\ref{fig:long-overfit}, right). With new batches, the search ends at 50.24\% on the benchmark and 49.85\% on the test set.

\begin{table}[H]
\centering
\small
\begin{tabular}{llrr}
\toprule
Examples per set & Labels & Gap added by reuse (pp) & 95\% interval (pp) \\
\midrule
32  & Random     & 14.02 & 12.01 to 16.02 \\
32  & Structured & 10.21 & 8.54 to 11.87 \\
128 & Random     & 8.26 & 7.30 to 9.23 \\
128 & Structured & 4.12 & 3.46 to 4.78 \\
\bottomrule
\end{tabular}
\caption{Effect of reuse after 256 rounds. \textbf{Examples per set} is the size of both the train set and each validation batch. \textbf{Gap added by reuse} is how much reuse increases benchmark minus test accuracy, in percentage points (pp), with paired \(t\)-intervals over 64 runs. Random labels are coin flips. Structured labels mostly follow an input rule.}
\label{tab:long-overfit}
\end{table}

Larger train sets and validation batches make the effect smaller (Table~\ref{tab:long-overfit}). As with a repeated exam, the score on a reused benchmark can rise while performance on new examples stays the same.

\subsection{Do the proposals have to adapt to the scores?}
\label{sec:banking-reuse}
We use TF--IDF and logistic regression to classify six BANKING77 intents \cite{banking77}. Each proposal changes a text feature or a classifier setting. One policy fixes the candidate list before scoring. The other edits the current winner. A candidate is kept only if it scores higher on the 12 validation examples of the current round. Across 32 rounds, reuse needs 12 distinct labeled examples and new batches need 384.

\begin{table}[H]
\centering
\small
\begin{tabular}{llrrr}
\toprule
Candidate proposals & Validation batch & Benchmark (\%) & Test (\%) & Gap (pp) \\
\midrule
List set in advance & Same each round & 90.36 & 85.35 & 5.01 \\
List set in advance & New each round  & 84.44 & 86.01 & -1.57 \\
Adaptive            & Same each round & 89.32 & 85.18 & 4.15 \\
Adaptive            & New each round  & 83.66 & 85.95 & -2.29 \\
\bottomrule
\end{tabular}
\caption{BANKING77 results after 32 rounds over 128 paired runs. The list set in advance fixes all candidates before scoring. Adaptive proposals change the current winner. Selection uses the same 12 examples or 12 new ones per round. \textbf{Benchmark} scores all models on \(B\). \textbf{Test} scores them on the independent test set. \textbf{Gap} is benchmark minus test accuracy in percentage points (pp), computed before rounding.}
\label{tab:banking-reuse}
\end{table}

When the list is set in advance, reuse adds 6.58 points to the gap and lowers test accuracy by 0.66 points (paired 95\% interval from \(-1.01\) to \(-0.30\)). With adaptive proposals, reuse adds 6.44 points. The difference between the two reuse effects is \(-0.14\) points (paired 95\% interval from \(-1.49\) to \(1.21\)). Although the number of rounds is the same, the two proposal policies try different numbers of configurations (Appendix~\ref{app:banking-reuse}).

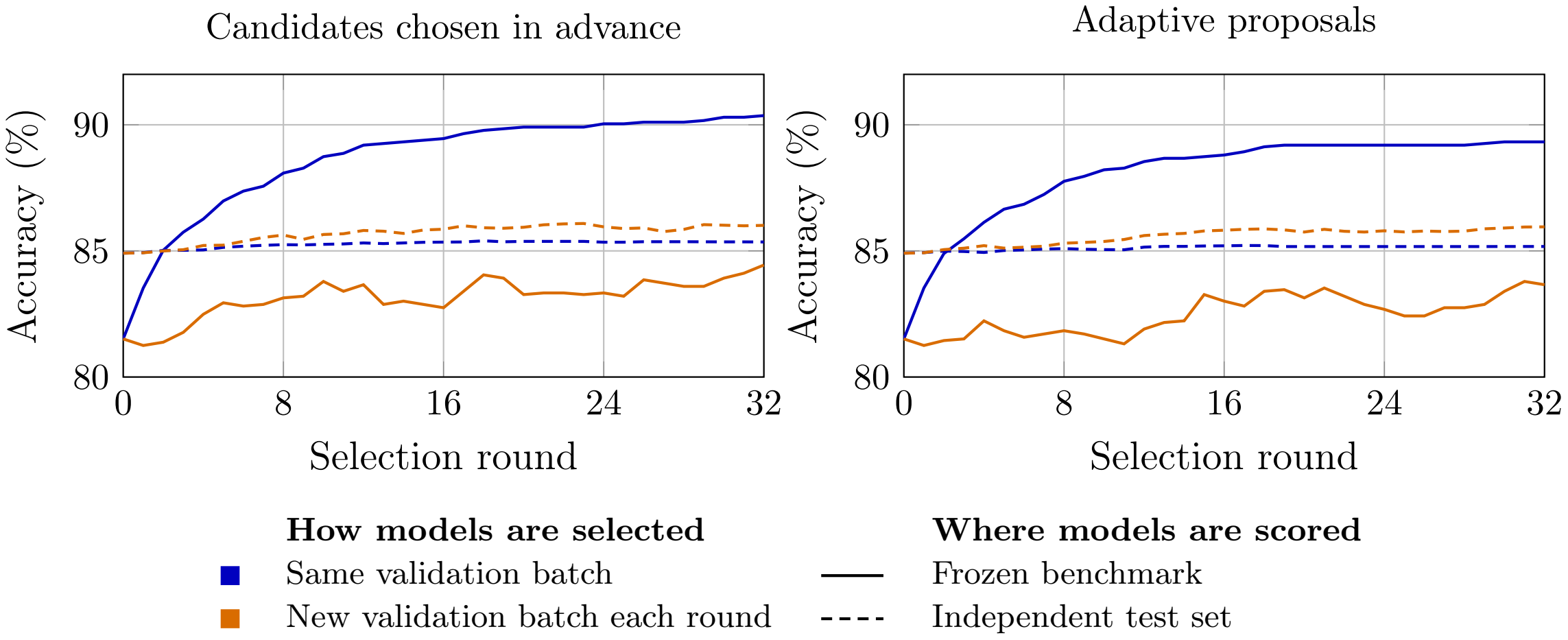
\begin{figure}[H]
\centering
\begin{tikzpicture}
\begin{groupplot}[group style={group size=2 by 1,horizontal sep=1.35cm},
  width=.47\textwidth,height=4.5cm,xmin=0,xmax=32,ymin=80,ymax=92,xtick={0,8,16,24,32},
  xlabel={Selection round},ylabel={Accuracy (\%)},
  grid=major,tick label style={font=\small},title style={font=\small}]
\nextgroupplot[title={Candidates chosen in advance},
  legend to name=bankingReuseLegend,
  legend columns=2,legend style={font=\footnotesize,draw=none,column sep=1em},
  legend cell align={left}]
\addlegendimage{empty legend}
\addlegendentry{\textbf{How models are selected}}
\addlegendimage{empty legend}
\addlegendentry{\textbf{Where models are scored}}
\addlegendimage{blue!75!black,only marks,mark=square*,mark size=2.4pt}
\addlegendentry{Same validation batch}
\addlegendimage{black,thick}
\addlegendentry{Frozen benchmark}
\addlegendimage{orange!85!black,only marks,mark=square*,mark size=2.4pt}
\addlegendentry{New validation batch each round}
\addlegendimage{black,densely dashed,thick}
\addlegendentry{Independent test set}
\addplot[blue!75!black,thick] coordinates {(0,81.5104) (1,83.5286) (2,85.026) (3,85.7422) (4,86.263) (5,86.9792) (6,87.3698) (7,87.5651) (8,88.0859) (9,88.2812) (10,88.737) (11,88.8672) (12,89.1927) (13,89.2578) (14,89.3229) (15,89.388) (16,89.4531) (17,89.6484) (18,89.7786) (19,89.8438) (20,89.9089) (21,89.9089) (22,89.9089) (23,89.9089) (24,90.0391) (25,90.0391) (26,90.1042) (27,90.1042) (28,90.1042) (29,90.1693) (30,90.2995) (31,90.2995) (32,90.3646)};
\addplot[blue!75!black,densely dashed,thick] coordinates {(0,84.9089) (1,84.9316) (2,85.0195) (3,85.0228) (4,85.0391) (5,85.14) (6,85.1855) (7,85.2214) (8,85.2474) (9,85.2376) (10,85.2604) (11,85.2767) (12,85.3158) (13,85.2897) (14,85.3158) (15,85.3418) (16,85.3483) (17,85.3548) (18,85.4004) (19,85.3613) (20,85.3776) (21,85.3776) (22,85.3776) (23,85.3776) (24,85.3451) (25,85.3451) (26,85.3646) (27,85.3646) (28,85.3646) (29,85.3613) (30,85.3581) (31,85.3581) (32,85.3548)};
\addplot[orange!85!black,thick] coordinates {(0,81.5104) (1,81.25) (2,81.3802) (3,81.7708) (4,82.487) (5,82.9427) (6,82.8125) (7,82.8776) (8,83.138) (9,83.2031) (10,83.7891) (11,83.3984) (12,83.6589) (13,82.8776) (14,83.0078) (15,82.8776) (16,82.7474) (17,83.3984) (18,84.0495) (19,83.9193) (20,83.2682) (21,83.3333) (22,83.3333) (23,83.2682) (24,83.3333) (25,83.2031) (26,83.8542) (27,83.724) (28,83.5938) (29,83.5938) (30,83.9193) (31,84.1146) (32,84.4401)};
\addplot[orange!85!black,densely dashed,thick] coordinates {(0,84.9089) (1,84.9251) (2,84.9967) (3,85.0488) (4,85.2148) (5,85.2279) (6,85.3809) (7,85.5339) (8,85.6283) (9,85.459) (10,85.651) (11,85.6803) (12,85.8105) (13,85.7812) (14,85.6934) (15,85.8301) (16,85.8594) (17,85.9961) (18,85.918) (19,85.8984) (20,85.9375) (21,86.0352) (22,86.071) (23,86.0872) (24,85.9538) (25,85.8854) (26,85.9115) (27,85.765) (28,85.8529) (29,86.0417) (30,86.0189) (31,85.9961) (32,86.0124)};
\nextgroupplot[title={Adaptive proposals}]
\addplot[blue!75!black,thick] coordinates {(0,81.5104) (1,83.5286) (2,84.8958) (3,85.4818) (4,86.1328) (5,86.6536) (6,86.849) (7,87.2396) (8,87.7604) (9,87.9557) (10,88.2161) (11,88.2812) (12,88.5417) (13,88.6719) (14,88.6719) (15,88.737) (16,88.8021) (17,88.9323) (18,89.1276) (19,89.1927) (20,89.1927) (21,89.1927) (22,89.1927) (23,89.1927) (24,89.1927) (25,89.1927) (26,89.1927) (27,89.1927) (28,89.1927) (29,89.2578) (30,89.3229) (31,89.3229) (32,89.3229)};
\addplot[blue!75!black,densely dashed,thick] coordinates {(0,84.9089) (1,84.9316) (2,84.9935) (3,84.9772) (4,84.9382) (5,85.0163) (6,85.0391) (7,85.0716) (8,85.0911) (9,85.0651) (10,85.0521) (11,85.0456) (12,85.1497) (13,85.179) (14,85.179) (15,85.1953) (16,85.2018) (17,85.2148) (18,85.2116) (19,85.1725) (20,85.1725) (21,85.1725) (22,85.1725) (23,85.1725) (24,85.1725) (25,85.1725) (26,85.1725) (27,85.1725) (28,85.1725) (29,85.1725) (30,85.1758) (31,85.1758) (32,85.1758)};
\addplot[orange!85!black,thick] coordinates {(0,81.5104) (1,81.25) (2,81.4453) (3,81.5104) (4,82.2266) (5,81.8359) (6,81.5755) (7,81.7057) (8,81.8359) (9,81.7057) (10,81.5104) (11,81.3151) (12,81.901) (13,82.1615) (14,82.2266) (15,83.2682) (16,83.0078) (17,82.8125) (18,83.3984) (19,83.4635) (20,83.138) (21,83.5286) (22,83.2031) (23,82.8776) (24,82.6823) (25,82.4219) (26,82.4219) (27,82.7474) (28,82.7474) (29,82.8776) (30,83.3984) (31,83.7891) (32,83.6589)};
\addplot[orange!85!black,densely dashed,thick] coordinates {(0,84.9089) (1,84.9251) (2,85.0521) (3,85.1074) (4,85.2083) (5,85.1107) (6,85.1465) (7,85.1855) (8,85.306) (9,85.3353) (10,85.3743) (11,85.4525) (12,85.6087) (13,85.6608) (14,85.6934) (15,85.791) (16,85.8203) (17,85.8561) (18,85.8724) (19,85.8333) (20,85.7487) (21,85.8561) (22,85.778) (23,85.7487) (24,85.7975) (25,85.752) (26,85.7878) (27,85.7682) (28,85.7845) (29,85.8757) (30,85.9082) (31,85.9473) (32,85.9538)};
\end{groupplot}
\node[anchor=north,yshift=-2pt] at (current bounding box.south) {\pgfplotslegendfromname{bankingReuseLegend}};
\end{tikzpicture}
\caption{BANKING77 accuracy over 32 rounds, averaged over 128 paired runs. The left panel sets all candidates in advance. In the right panel, proposals change the current winner. Blue reuses 12 examples. Orange draws 12 new ones per round. Solid and dashed lines score models on the same benchmark and the independent test set, respectively.}
\label{fig:banking-reuse}
\end{figure}

Thus, the benchmark can inflate the winner's score even if developers plan all their submissions in advance. In our experiment, one bit per comparison (whether the candidate beat the current model) is enough to produce the same sequence of model choices. How much adapting the submissions adds to this effect remains uncertain.

\subsection{How close does selection get to training on the benchmark?}
As a reference, we use a Transformer trained directly on the benchmark with the same search budget. One search trains and selects on \(B\). The other two train on \(T\) and select either on \(B\) or on a new validation batch in each round. All three use the same number of proposals and training examples and start from the same architecture and initialization seed.

\begin{table}[!htbp]
\centering
\small
\setlength{\tabcolsep}{4.5pt}
\begin{tabular}{lrrr}
\toprule
Model or selection schedule & On \(B\) (\%) & Test (\%) & \shortstack{Share of direct-fit\\gain (\%)} \\
\midrule
Starting model trained on \(T\) & 73.24 & 72.36 & 0.0 \\
Train on \(T\), select on \(B\) each round & 81.35 & 75.12 & 30.3 \\
Train on \(T\), select on a new batch each round & 75.52 & 75.04 & 8.5 \\
Train and select on \(B\) & 100.00 & 72.16 & 100.0 \\
\bottomrule
\end{tabular}
\caption{Transformer results after 64 rounds, using 64 training examples, 64 examples per validation batch, and 200 optimizer steps per model. The starting model is the common baseline for the two schedules trained on \(T\). \textbf{On \(B\)} and \textbf{Test} report accuracy on the frozen benchmark and independent test set. \textbf{Share of direct-fit gain} is the benchmark improvement over the starting model divided by the gain achieved by the direct-fit run.}
\label{tab:direct-fit-summary}
\end{table}

Compared with new batches, reusing \(B\) for selection adds 5.83 points on \(B\) (paired 95\% interval from 4.65 to 7.01) and 0.08 points on the independent test set (\(-0.83\) to \(0.99\)). For comparison, the model trained on \(T\) starts at 73.24\% on \(B\). Fitting the same initial architecture on \(B\) reaches 99.54\%, and the direct-fit search ends at 100\%. Relative to this reference gain of 26.76 points, selection on \(B\) recovers \(8.11/26.76 \approx 30.3\%\). With new batches, the share is 8.5\%. Appendix~\ref{app:direct-fit} gives the other settings. Benchmark scores alone can thus recover part of the gain from training on the benchmark labels, but this gain does not carry over to new examples.

\subsection{What changes when the developer sees public test scores?}
\label{sec:public-test-feedback}
We study how a language-model agent chooses classifiers when it sees public test results. The agent writes classifier code, receives scores for completed experiments, and chooses a final model. Both versions see the validation accuracy of each completed experiment. One also sees the accuracy on a frozen public test set. The agent can use all scores it receives to design the next experiment and choose the final model.

We run Qwen3.8-27B \cite{qwen38-editor} on five text classification tasks, with 32 paired runs per task and a common comparison at round 16. Within each run, both versions use the same starting model, a train set of 144 examples, a separate validation set of 48 examples, and a public test set of 48 examples. The validation and public test sets do not change during the search. The evaluator fits each proposed pipeline on the train set. It reports aggregate scores and withholds the individual validation and test examples and labels. We score each chosen model on the same independent private test set after the loop.

The agent writes a Python expression that can combine word and character features and change the classifier. If a proposal repeats a pipeline or cannot be fitted, the agent can try up to four more times in that round. Appendix~\ref{app:public-test-feedback} describes the retry and selection procedures and gives the 24-round comparison with Qwen2.5-3B-Instruct on BANKING77 and AG News.

\begin{table}[!htbp]
\centering
\small
\begin{tabular}{lrrr}
\toprule
Task & Public test (pp) & Private test (pp) & Gap (pp) \\
\midrule
BANKING77 & \(+3.91\) [\(2.60\), \(5.21\)] & \(-0.47\) [\(-1.36\), \(0.43\)] & \(+4.38\) [\(2.79\), \(5.96\)] \\
AG News & \(+4.17\) [\(1.82\), \(6.51\)] & \(+1.57\) [\(0.71\), \(2.43\)] & \(+2.60\) [\(0.60\), \(4.59\)] \\
SST-2 & \(+7.36\) [\(5.29\), \(9.42\)] & \(-0.17\) [\(-1.48\), \(1.13\)] & \(+7.53\) [\(5.17\), \(9.89\)] \\
TweetEval Emotion & \(+7.62\) [\(5.24\), \(9.99\)] & \(-0.89\) [\(-2.14\), \(0.35\)] & \(+8.51\) [\(5.90\), \(11.12\)] \\
CLINC150 Travel & \(+1.76\) [\(0.97\), \(2.55\)] & \(+1.84\) [\(0.63\), \(3.05\)] & \(-0.08\) [\(-1.06\), \(0.90\)] \\
\bottomrule
\end{tabular}
\caption{Effect of showing public test scores to Qwen3.8-27B after 16 rounds. Each entry subtracts the result when only validation scores are shown from the result when validation and public test scores are shown. \textbf{Public test} scores both chosen models on the same frozen public test set. \textbf{Private test} scores both on the same independent test set. The \textbf{gap} is public minus private test accuracy. A positive gap change means that showing the public score widens the gap. Changes are in percentage points (pp), with pointwise paired 95\% \(t\)-intervals over 32 runs per task.}
\label{tab:public-test-five}
\end{table}

On all five tasks, public accuracy goes up when the agent sees the public test score. The public--private gap widens by 2.60 to 8.51 points on four tasks, with the largest increases on SST-2 and TweetEval Emotion (Figure~\ref{fig:public-test-five}). On CLINC150 Travel, public accuracy increases by 1.76 points and private accuracy by 1.84 points. The estimated change in the gap is \(-0.08\) points.

\begin{figure}[H]
\centering
\begin{tikzpicture}
\begin{axis}[width=.79\textwidth,height=4.6cm,xmin=-.35,xmax=16.35,ymin=-1.05,ymax=9.5,
  xtick={0,4,8,16},xlabel={Proposal round},ylabel={Change in public--private gap (pp)},
  grid=major,tick label style={font=\small},legend columns=3,
  legend style={at={(.5,-.35)},anchor=north,font=\footnotesize,draw=none},
  legend cell align={left}]
\addplot[blue!75!black,thick,mark=*] coordinates {(0,0.000) (4,2.852) (8,4.010) (16,4.375)};
\addlegendentry{BANKING77}
\addplot[orange!80!black,thick,mark=square*] coordinates {(0,0.000) (4,3.385) (8,3.591) (16,2.596)};
\addlegendentry{AG News}
\addplot[teal!85!black,thick,mark=triangle*] coordinates {(0,0.000) (4,4.165) (8,5.257) (16,7.531)};
\addlegendentry{SST-2}
\addplot[violet!85!black,thick,mark=diamond*] coordinates {(0,0.000) (4,4.174) (8,6.766) (16,8.508)};
\addlegendentry{TweetEval Emotion}
\addplot[black,thick,mark=x] coordinates {(0,0.000) (4,0.547) (8,0.004) (16,-0.082)};
\addlegendentry{CLINC150 Travel}
\end{axis}
\end{tikzpicture}
\caption{Change in the public--private gap when the code-writing agent sees the public test score. Each point subtracts the gap when only the validation score is shown from the gap when both scores are shown. Round zero compares the shared starting model with itself. Table~\ref{tab:public-test-five} gives intervals for the final checkpoint.}
\label{fig:public-test-five}
\end{figure}
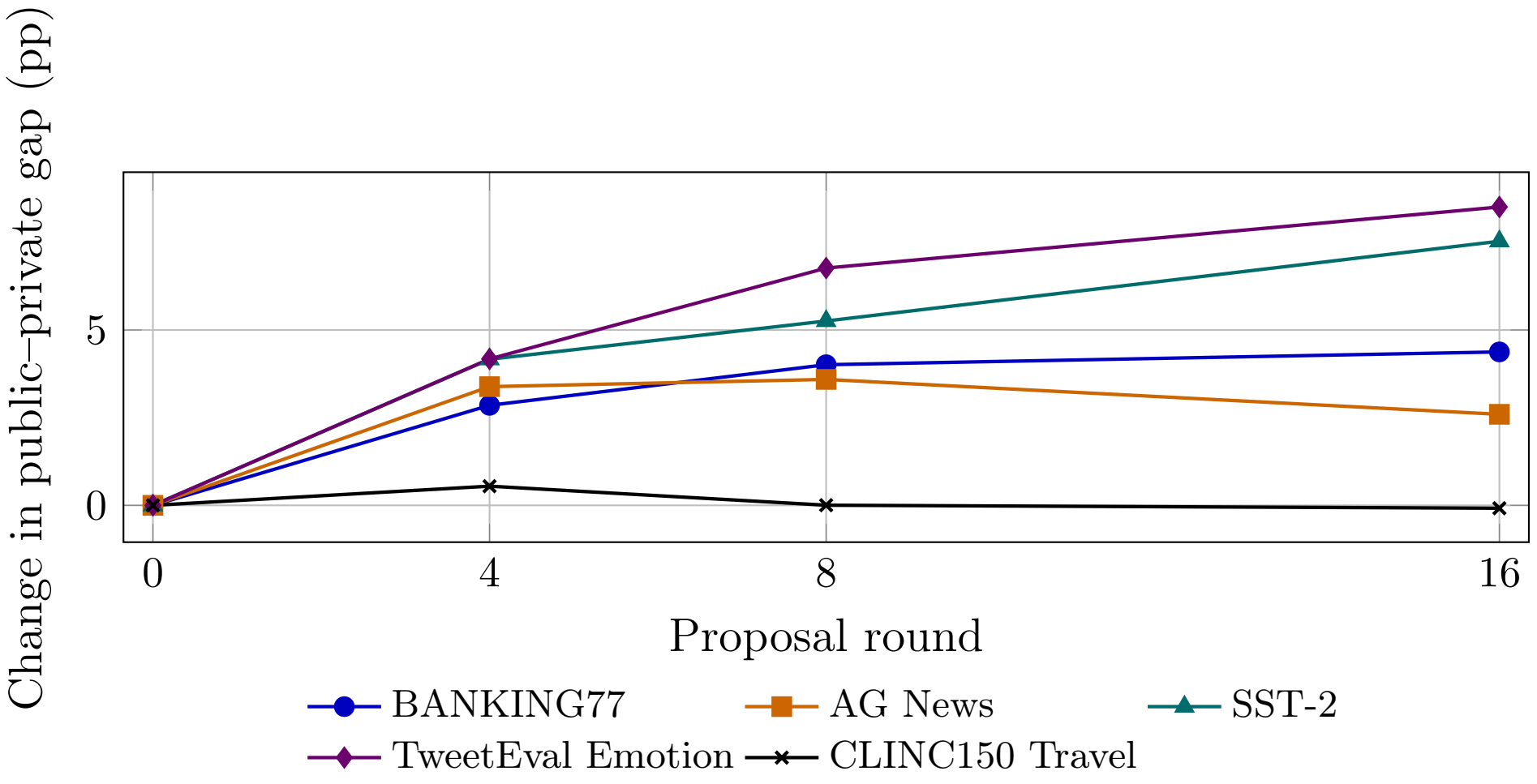

\endgroup

\section{Stricter updates on a fixed benchmark}
\label{sec:stricter-updates}
Can we limit benchmark overfitting if we have only one small labeled validation set? We keep the 12-example BANKING77 benchmark from Section~\ref{sec:banking-reuse} and change the rule for replacing the current model. The adaptive proposer edits the model selected in the previous round. We measure how a stricter replacement rule changes the benchmark--test gap, the independent test accuracy and the number of updates.

\subsection{When does the benchmark trigger an update?}
With exact scores, a candidate replaces the current model whenever it gets more benchmark examples right. We also test the paired rule from Ladder \cite{ladder}. On each example, the candidate can fix an error, introduce one, or leave correctness unchanged. Ladder accepts the candidate and releases its score when the average gain exceeds one standard error of these paired changes. After a rejection, the model and the reported score stay the same.

On 12 examples, one extra correct prediction raises accuracy by 8.33 percentage points. The paired rule requires at least two net corrections. Suppose the current model gets nine examples right. A candidate that fixes two errors and keeps all nine correct predictions passes the rule. A candidate that fixes three errors and introduces one also gets 11 out of 12 right. Because of its wins and losses, the standard error is larger, and the candidate fails the rule. The update threshold therefore depends on the standard error. The confidence intervals reported below are computed separately, across runs.

We use the same train set, starting model, and independent test set as in Section~\ref{sec:banking-reuse}. There are 128 paired runs with 32 proposals each. We repeat the comparison with a list set in advance and with proposals that edit the current winner. Both fixed methods use 12 labeled validation examples. The new-batch comparison uses 12 per round and 384 in total. After the loop, we score all selected models on the same benchmark \(B\) and on the 240-example test set \(A\).

\subsection{Less score inflation, fewer model updates}
With adaptive proposals, Ladder reduces the mean benchmark--test gap by 4.37 percentage points relative to exact scores (paired 95\% interval from 3.40 to 5.33). This is mostly due to the benchmark score, which drops by 4.43 points. Independent test accuracy changes by \(-0.06\) points (interval from \(-0.32\) to \(0.19\)). With a list set in advance, the gap shrinks by 3.91 points (3.15 to 4.68) and test accuracy changes by \(-0.12\) points (\(-0.35\) to \(0.10\)). These paired intervals describe variation across runs on the same task and test set.

\begin{table}[H]
\centering
\small
\setlength{\tabcolsep}{5pt}
\begin{tabular}{lrrrrrr}
\toprule
Validation feedback & \shortstack{Validation\\examples} & \shortstack{Benchmark\\(\%)} & \shortstack{Test\\(\%)} & \shortstack{Gap\\(pp)} & \shortstack{Absolute\\gap (pp)} & \shortstack{Accepted\\updates} \\
\midrule
Starting model (round 0) & 0 & 81.51 & 84.91 & -3.40 & 8.90 & 0.00 \\
\addlinespace
\multicolumn{7}{l}{\textit{Candidate list set in advance}} \\
Fixed, exact scores &  12 & 90.36 & 85.35 &  5.01 & 8.61 & 0.93 \\
Fixed, Ladder       &  12 & 86.33 & 85.23 &  1.10 & 7.33 & 0.26 \\
New real batches    & 384 & 84.44 & 86.01 & -1.57 & 8.88 & 6.35 \\
\addlinespace
\multicolumn{7}{l}{\textit{Adaptive proposals}} \\
Fixed, exact scores &  12 & 89.32 & 85.18 &  4.15 & 8.68 & 0.81 \\
Fixed, Ladder       &  12 & 84.90 & 85.11 & -0.22 & 7.41 & 0.18 \\
New real batches    & 384 & 83.66 & 85.95 & -2.29 & 8.34 & 5.27 \\
\bottomrule
\end{tabular}
\caption{BANKING77 means over 128 paired runs. The first row gives the shared starting model and the other rows show results after 32 rounds. Both fixed searches use the same batch: \textbf{exact scores} accepts any improvement and \textbf{Ladder} uses the paired rule. The last row of each group uses 12 new examples per round. Validation examples counts distinct labeled records used in the search. We score every model on \(B\) and \(A\) and average the signed and absolute differences across runs, in percentage points (pp). \textbf{Accepted updates} is the mean number of model replacements per run.}
\label{tab:ladder}
\end{table}

\begin{figure}[H]
\centering
\begin{tikzpicture}[
  exact score line/.style={blue!75!black,thick},
  ladder line/.style={violet!85!black,thick,densely dashed},
  new batch line/.style={orange!85!black,thick,dashdotted}
]
\pgfplotstableread{
round fixedgap laddergap freshgap fixedupdated ladderupdated freshupdated
0 -3.3984 -3.3984 -3.3984 0.0000 0.0000 0.0000
1 -1.4030 -2.9004 -3.6751 20.3125 2.3438 17.1875
2 -0.0977 -2.2624 -3.6068 31.2500 5.4688 38.2812
3 0.5046 -2.1419 -3.5970 36.7188 6.2500 52.3438
4 1.1947 -2.0345 -2.9818 43.7500 7.0312 63.2812
5 1.6374 -1.5397 -3.2747 46.8750 10.1562 69.5312
6 1.8099 -1.4225 -3.5710 47.6562 10.9375 74.2188
7 2.1680 -1.3151 -3.4798 50.7812 11.7188 77.3438
8 2.6693 -1.1914 -3.4701 53.1250 12.5000 82.0312
9 2.8906 -1.1914 -3.6296 55.4688 12.5000 84.3750
10 3.1641 -0.9310 -3.8639 55.4688 13.2812 87.5000
11 3.2357 -0.9310 -4.1374 56.2500 13.2812 89.0625
12 3.3919 -0.7324 -3.7077 57.8125 14.8438 90.6250
13 3.4928 -0.7324 -3.4993 57.8125 14.8438 93.7500
14 3.4928 -0.5990 -3.4668 57.8125 15.6250 94.5312
15 3.5417 -0.4785 -2.5228 57.8125 15.6250 95.3125
16 3.6003 -0.4785 -2.8125 57.8125 15.6250 96.0938
17 3.7174 -0.4785 -3.0436 59.3750 15.6250 96.0938
18 3.9160 -0.4785 -2.4740 60.9375 15.6250 96.8750
19 4.0202 -0.3581 -2.3698 61.7188 16.4062 98.4375
20 4.0202 -0.3581 -2.6107 61.7188 16.4062 99.2188
21 4.0202 -0.3581 -2.3275 61.7188 16.4062 99.2188
22 4.0202 -0.3581 -2.5749 61.7188 16.4062 99.2188
23 4.0202 -0.3581 -2.8711 61.7188 16.4062 99.2188
24 4.0202 -0.3581 -3.1152 61.7188 16.4062 99.2188
25 4.0202 -0.3581 -3.3301 61.7188 16.4062 99.2188
26 4.0202 -0.3581 -3.3659 61.7188 16.4062 99.2188
27 4.0202 -0.3581 -3.0208 61.7188 16.4062 99.2188
28 4.0202 -0.3581 -3.0371 61.7188 16.4062 100.0000
29 4.0853 -0.3581 -2.9980 62.5000 16.4062 100.0000
30 4.1471 -0.2181 -2.5098 62.5000 17.1875 100.0000
31 4.1471 -0.2181 -2.1582 62.5000 17.1875 100.0000
32 4.1471 -0.2181 -2.2949 62.5000 17.1875 100.0000
}\ladderdata
\begin{groupplot}[
  group style={group size=2 by 1,horizontal sep=1.5cm},
  width=.46\textwidth,height=4.5cm,
  xmin=0,xmax=32,xtick={0,8,16,24,32},
  xlabel={Selection round},grid=major,
  tick label style={font=\small}
]
\nextgroupplot[
  ylabel={Benchmark--test gap (pp)},ymin=-5,ymax=5,ytick={-4,-2,0,2,4},
  legend to name=bankingLadderLegend,legend columns=3,
  legend style={font=\footnotesize,draw=none,column sep=1em}
]
\addplot[gray,densely dotted,forget plot] coordinates {(0,0) (32,0)};
\addplot[exact score line] table[x=round,y=fixedgap] {\ladderdata};
\addlegendentry{Fixed, exact scores}
\addplot[ladder line] table[x=round,y=laddergap] {\ladderdata};
\addlegendentry{Fixed, Ladder}
\addplot[new batch line] table[x=round,y=freshgap] {\ladderdata};
\addlegendentry{New real batches}

\nextgroupplot[ylabel={Runs with an update (\%)},ymin=0,ymax=104,ytick={0,25,50,75,100}]
\addplot[exact score line] table[x=round,y=fixedupdated] {\ladderdata};
\addplot[ladder line] table[x=round,y=ladderupdated] {\ladderdata};
\addplot[new batch line] table[x=round,y=freshupdated] {\ladderdata};
\end{groupplot}
\node[anchor=north,yshift=-2pt] at (current bounding box.south)
  {\pgfplotslegendfromname{bankingLadderLegend}};
\end{tikzpicture}
\caption{Adaptive BANKING77 searches over 32 rounds. The left panel shows mean accuracy on the common fixed benchmark minus independent test accuracy, in percentage points (pp). The dotted horizontal line marks zero. The right panel shows the percentage of the 128 paired runs that have accepted at least one update by each round. Exact scores and Ladder both use the same 12 validation examples. New real batches use 12 different examples per round. Round zero is the shared starting model.}
\label{fig:banking-ladder}
\end{figure}
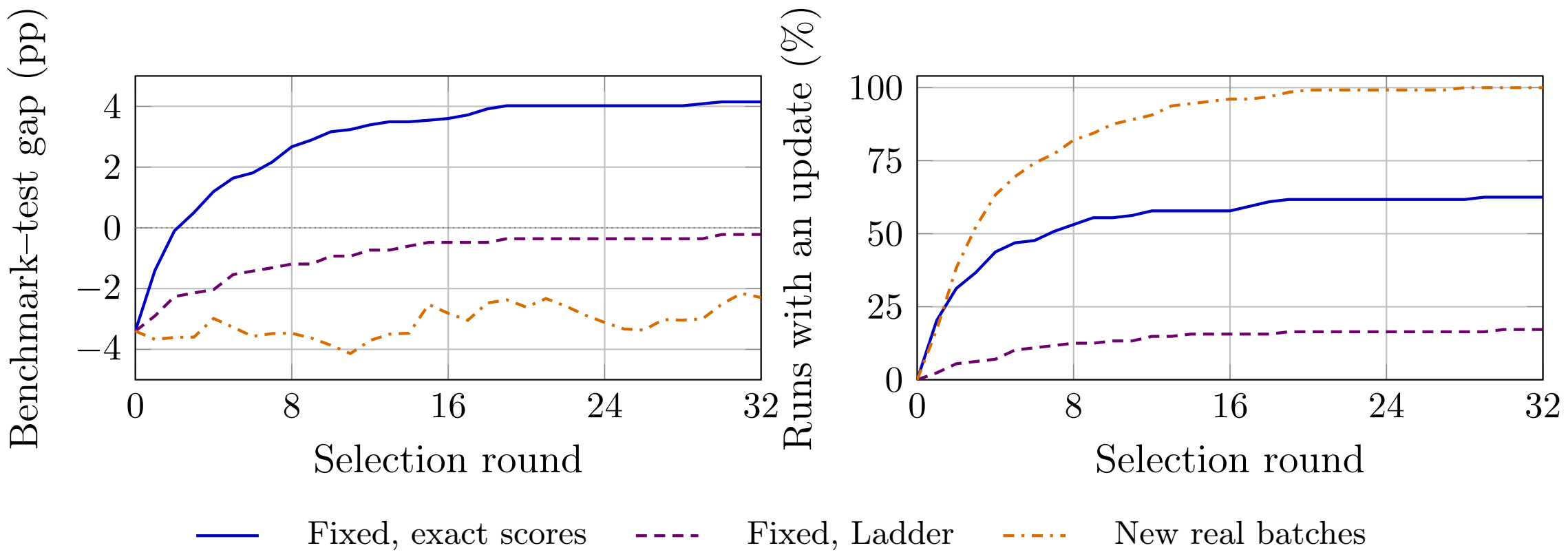

The signed gap can be close to zero when positive and negative errors cancel out across runs, so we also look at the absolute gap. With adaptive proposals, the mean absolute gap falls from 8.68 to 7.41 points under Ladder (Table~\ref{tab:ladder}). Ladder leaves the starting model in place in 106 of 128 adaptive runs, compared with 48 under exact scores (Figure~\ref{fig:banking-ladder}). In 40 runs, the starting model already gets at least 11 examples right, so it has no room for the two net corrections Ladder requires. With new real batches, every adaptive run accepts at least one update, and final test accuracy is 0.84 points higher than with Ladder (paired 95\% interval from 0.46 to 1.22).

A simpler rule that requires two net corrections makes the same acceptance decisions as paired Ladder throughout the adaptive runs. With the candidate list set in advance, the two rules differ by less than 0.01 points in mean test accuracy. A proposer that uses the released scores directly would let us test score disclosure separately from the replacement rule.

\section{Refreshing validation data}
\label{sec:validation-refresh}
Section~\ref{sec:stricter-updates} kept the validation examples fixed and changed which improvements could trigger an update. Here we vary the validation data used for selection. We first ask whether a separate fixed validation set is needed when labeled examples are easy to generate. Then we compare rotation over a finite pool with generating new examples. Independent test accuracy measures how well the resulting choices transfer to new data.

Even with fresh batches, the chosen model can look better on the batch that selected it. A new batch each round limits how much the search can gain by selecting models on the same examples repeatedly. For a task with a reliable sampler from the target distribution, consider a model selected using all batches up to round \(k\). If the next batch is drawn independently and we score that model before making any further choice, its expected accuracy on the batch equals its target-population accuracy. The next batch can therefore serve as a test set drawn on demand, even after an adaptive search.

\begingroup
\setlength{\intextsep}{8pt plus 2pt minus 2pt}

\Needspace{16\baselineskip}
\subsection{Can fresh batches replace a fixed validation set?}
In the structured Transformer task, four searches train on the same train set and compare candidates on 64 examples per round. The reference search selects on a separate fixed validation set \(V\). The other searches select on the train set \(T\), the frozen benchmark \(B\), or a new simulator batch each round. The same simulator draws the independent test set \(A\). We evaluate all four searches on \(B\) and \(A\) after 64 rounds.

\begin{table}[H]
\centering
\small
\begin{tabular}{lrrrr}
\toprule
Source used for selection & Examples used & On \(B\) (\%) & Test (\%) & Test change (pp) \\
\midrule
Separate fixed validation set \(V\) & 64 & 76.37 & 76.21 & Reference \\
New simulator batch each round & 4,096 & 76.73 & 76.01 & \(-0.20\) [\(-1.06\), \(0.66\)] \\
Frozen benchmark \(B\) & 64 & 81.64 & 75.98 & \(-0.23\) [\(-1.08\), \(0.62\)] \\
Train set \(T\) & 64 & 71.81 & 71.93 & \(-4.28\) [\(-5.40\), \(-3.16\)] \\
\bottomrule
\end{tabular}
\caption{Structured Transformer task after 64 rounds over 48 paired runs. The reference selects on a fixed \(V\) separate from \(T\), \(B\), and \(A\). Each other row uses the named source. \textbf{Examples used} counts distinct labeled draws that enter selection. All labels come from the simulator. \textbf{On \(B\)} and \textbf{Test} give accuracy on the shared benchmark and separate test set. \textbf{Test change} subtracts reference test accuracy in percentage points (pp), with paired 95\% \(t\)-intervals in brackets.}
\label{tab:validation-source}
\end{table}

With new batches, test accuracy is 76.01\%, close to the 76.21\% of the reference. Using \(B\) for selection raises its own score by 5.27 points (paired 95\% interval from 4.09 to 6.46), with little change on \(A\). Selecting on the train set \(T\) lowers test accuracy by 4.28 points relative to selection on \(V\). Appendix~\ref{app:replacement-details} gives the sampling and cost details.

The interval describes the uncertainty of this difference, but it does not show that the two schedules are equivalent. Showing practical equivalence would require a margin, set in advance, for an acceptable change in test accuracy.

\Needspace{16\baselineskip}
\subsection{Does rotation prevent overfitting to a finite pool?}
The Transformer gets a pool of four disjoint batches, each with 32 examples. One search always uses the first batch. Another visits each batch in order and returns to the first in round five. A third draws 32 examples without replacement within each round, so examples can reappear in later rounds. A comparison outside the pool draws a new simulator batch each round. All methods score the same number of examples per round. Unlike the finite schedules, the new-batch search keeps getting unseen examples after the pool has been used up.

\begin{table}[H]
\centering
\small
\begin{tabular}{lrrrrr}
\toprule
Validation schedule & \shortstack{Examples\\used} & \shortstack{First batch\\(\%)} & \shortstack{Whole pool\\(\%)} & \shortstack{Test\\(\%)} & \shortstack{Pool--test\\gap (pp)} \\
\midrule
Fixed first batch & 32 & 80.53 & 74.24 & 72.43 & 1.80 \\
Rotate through batches & 128 & 74.93 & 74.40 & 71.88 & 2.52 \\
Resample from the pool & 128 & 75.85 & 75.55 & 72.13 & 3.42 \\
New simulator batches & 2,048 & 70.77 & 71.09 & 71.27 & -0.18 \\
\bottomrule
\end{tabular}
\caption{Structured Transformer task with a 128-example pool after 64 rounds over 48 paired runs. Fixed reuses its first batch, rotation cycles through four batches, and resampling draws a subset of the pool each round. The simulator draws outside the pool. \textbf{Examples used} counts distinct labeled draws used for selection. The accuracy columns score all selected models on the first batch, the whole pool, and the independent test set, respectively. \textbf{Pool--test gap} subtracts test accuracy from whole-pool accuracy in percentage points (pp).}
\label{tab:finite-pool}
\end{table}

When rotation comes back to the first batch for the first time, its first-batch gap rises from \(-0.07\) to \(2.28\) points (Figure~\ref{fig:finite-pool}). At round 64, both rotation and resampling have a smaller gap on that batch than fixed reuse. In this 128-example pool, resampling adds 1.62 points to the whole-pool gap (paired 95\% interval from 0.66 to 2.57) and changes test accuracy by \(-0.30\) points (\(-1.35\) to \(0.75\)). At the other pool sizes the observed whole-pool gap changes are smaller, with intervals that include zero (Appendix~\ref{app:finite-pool}). A smaller gap on the first batch can therefore come with a larger gap on the pool as a whole.

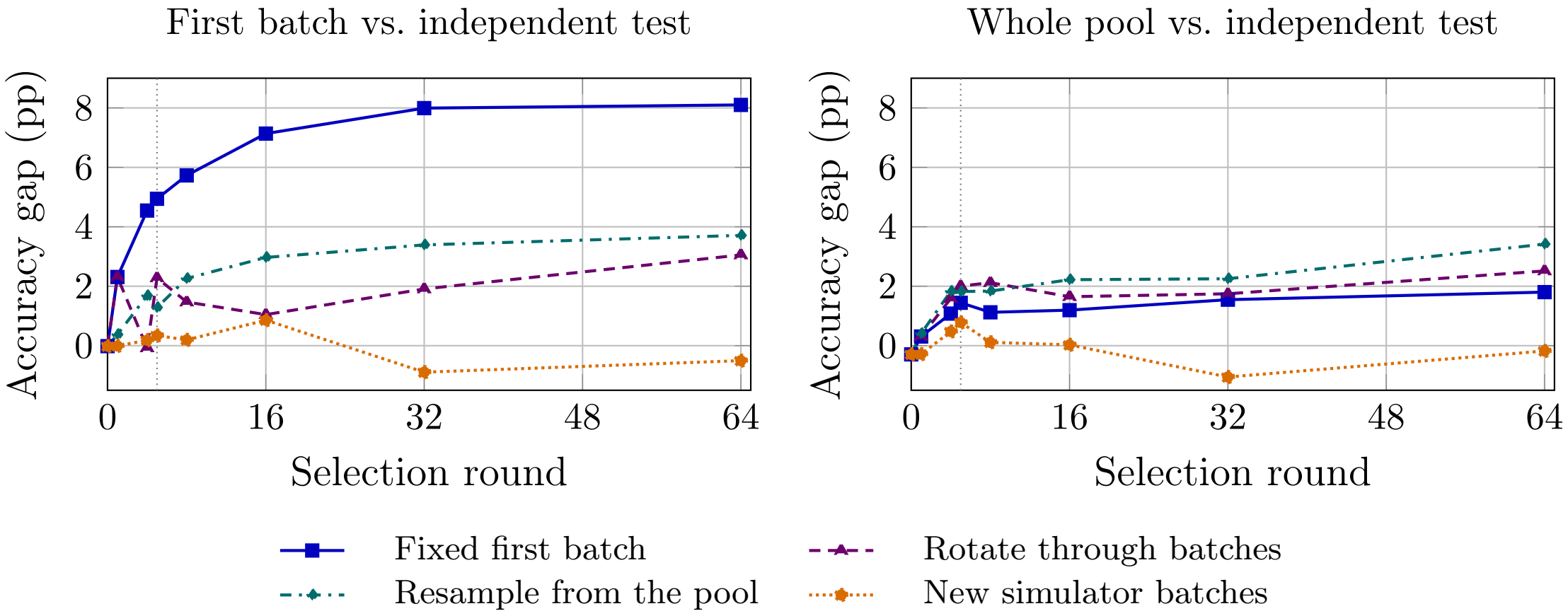
\begin{figure}[H]
\centering
\begin{tikzpicture}[
  fixed pool line/.style={blue!75!black,thick,mark=square*},
  rotating pool line/.style={violet!85!black,thick,densely dashed,mark=triangle*},
  resampled pool line/.style={teal!85!black,thick,dashdotted,mark=diamond*},
  simulator line/.style={orange!85!black,thick,densely dotted,mark=*}
]
\pgfplotstableread{
round fixedfirst rotatefirst randomfirst freshfirst fixedpool rotatepool randompool freshpool
0 -0.0158 -0.0158 -0.0158 -0.0158 -0.2925 -0.2925 -0.2925 -0.2925
1 2.3107 2.3107 0.3764 -0.0092 0.3087 0.3087 0.4089 -0.2858
4 4.5466 -0.0727 1.6846 0.1841 1.0798 1.5874 1.8311 0.4771
5 4.9428 2.2817 1.2843 0.3418 1.4435 2.0050 1.8214 0.7812
8 5.7287 1.4689 2.2603 0.1933 1.1225 2.1200 1.8372 0.1119
16 7.1365 1.0457 2.9689 0.8586 1.1958 1.6479 2.2202 0.0285
32 7.9931 1.9089 3.3910 -0.8916 1.5477 1.7461 2.2517 -1.0544
64 8.1009 3.0528 3.7114 -0.5040 1.8021 2.5157 3.4185 -0.1785
}\finitepooldata
\begin{groupplot}[
  group style={group size=2 by 1,horizontal sep=1.5cm},
  width=.46\textwidth,height=4.5cm,
  xmin=0,xmax=65,xtick={0,16,32,48,64},
  ymin=-1.5,ymax=9,ytick={0,2,4,6,8},
  xlabel={Selection round},grid=major,
  ylabel={Accuracy gap (pp)},every axis plot/.append style={mark size=1.5pt},
  tick label style={font=\small},title style={font=\small}
]
\nextgroupplot[
  title={First batch vs.\ independent test},
  legend to name=finitePoolLegend,legend columns=2,
  legend style={font=\footnotesize,draw=none,column sep=1em},
  legend cell align={left}
]
\addplot[gray,densely dotted,forget plot] coordinates {(5,-1.5) (5,9)};
\addplot[fixed pool line] table[x=round,y=fixedfirst] {\finitepooldata};
\addlegendentry{Fixed first batch}
\addplot[rotating pool line] table[x=round,y=rotatefirst] {\finitepooldata};
\addlegendentry{Rotate through batches}
\addplot[resampled pool line] table[x=round,y=randomfirst] {\finitepooldata};
\addlegendentry{Resample from the pool}
\addplot[simulator line] table[x=round,y=freshfirst] {\finitepooldata};
\addlegendentry{New simulator batches}

\nextgroupplot[title={Whole pool vs.\ independent test}]
\addplot[gray,densely dotted,forget plot] coordinates {(5,-1.5) (5,9)};
\addplot[fixed pool line] table[x=round,y=fixedpool] {\finitepooldata};
\addplot[rotating pool line] table[x=round,y=rotatepool] {\finitepooldata};
\addplot[resampled pool line] table[x=round,y=randompool] {\finitepooldata};
\addplot[simulator line] table[x=round,y=freshpool] {\finitepooldata};
\end{groupplot}
\node[anchor=north,yshift=-2pt] at (current bounding box.south)
  {\pgfplotslegendfromname{finitePoolLegend}};
\end{tikzpicture}
\caption{Accuracy gaps over the same runs as Table~\ref{tab:finite-pool}. The left panel subtracts independent test accuracy from accuracy on the first batch. The right panel subtracts it from accuracy on the whole validation pool. Markers show measured checkpoints. The vertical dotted line marks round five, when rotation first comes back to the first batch.}
\label{fig:finite-pool}
\end{figure}

\Needspace{12\baselineskip}
\subsection{Does refreshing generated batches reduce overfitting?}
\label{sec:generated-refresh}
We compare four ways to provide validation feedback. For each of two sources, real or generated, the search either reuses the first batch or gets a new batch of the same size each round. For a given source, the fixed and fresh searches start from the same batch. Within each run, all four searches share the train set, starting model, and proposal budget. The search proposes random changes to the current classifier and keeps a candidate if it scores higher on that round's batch.

We run this comparison on five text tasks and two tabular datasets. For text, Qwen2.5-3B-Instruct writes examples from label definitions and sampled contexts. We fit TF--IDF and logistic regression classifiers on 144 real examples and run 32 rounds with batches of 12. For the tabular datasets, we fit decision trees and generate examples by same-class interpolation, as in SMOTE \cite{smote}. We run 16 rounds with batches of eight examples on WDBC and four on Wine. After selection, we score each model on the first real and first synthetic validation batches and on separate real and synthetic test sets. Appendix~\ref{app:generated-refresh} gives dataset details and test accuracies for all four searches.

\begin{table}[H]
\centering
\small
\setlength{\tabcolsep}{4pt}
\begin{tabular}{lrrrr}
\toprule
Task & Runs & \shortstack{Synthetic gap\\change (pp)} & \shortstack{Real gap\\change (pp)} & \shortstack{Real test change\\(synthetic feedback, pp)} \\
\midrule
\multicolumn{5}{l}{\textit{Text generated by Qwen}} \\
BANKING77 & 32 & \(-8.85\) [\(-11.62\), \(-6.09\)] & \(-5.47\) [\(-8.05\), \(-2.89\)] & \(+0.76\) [\(0.09\), \(1.43\)] \\
AG News & 32 & \(-7.11\) [\(-10.42\), \(-3.80\)] & \(-9.35\) [\(-12.49\), \(-6.21\)] & \(+1.49\) [\(0.50\), \(2.48\)] \\
SST-2 & 48 & \(-8.85\) [\(-11.87\), \(-5.84\)] & \(-12.29\) [\(-15.45\), \(-9.13\)] & \(+0.32\) [\(-0.18\), \(0.82\)] \\
CLINC150 Travel & 48 & \(-7.80\) [\(-10.28\), \(-5.33\)] & \(-0.94\) [\(-1.88\), \(0.01\)] & \(+0.31\) [\(-0.09\), \(0.72\)] \\
TweetEval Emotion & 48 & \(-10.26\) [\(-13.49\), \(-7.03\)] & \(-14.12\) [\(-17.19\), \(-11.04\)] & \(+1.15\) [\(0.11\), \(2.20\)] \\
\midrule
\multicolumn{5}{l}{\textit{Tabular examples generated by interpolation}} \\
WDBC & 128 & \(-3.40\) [\(-4.54\), \(-2.26\)] & \(-4.55\) [\(-5.83\), \(-3.27\)] & \(+0.05\) [\(-0.26\), \(0.35\)] \\
Wine & 128 & \(-4.90\) [\(-6.66\), \(-3.15\)] & \(-9.18\) [\(-11.88\), \(-6.48\)] & \(0.00\) [\(-0.97\), \(0.97\)] \\
\bottomrule
\end{tabular}
\caption{Fresh minus fixed results for each source of validation data. Each gap is first-batch accuracy minus accuracy on a separate test set from the same source. The synthetic and real gap changes compare the two searches that select on generated and on real examples, respectively. Negative values mean a smaller gap with fresh batches. The last column compares the two synthetic searches on the independent real test set. Each pair uses the same first batch and test set. WDBC stands for Wisconsin Diagnostic Breast Cancer. Values are in percentage points (pp) with pointwise paired 95\% \(t\)-intervals.}
\label{tab:generated-refresh}
\end{table}

Using a new synthetic batch each round lowers the synthetic gap by 7.11 to 10.26 points on the text tasks and by 3.40 to 4.90 points on the tabular tasks. On the text tasks, most of this difference comes from lower accuracy on the first batch when it is used only once. On TweetEval Emotion, for example, refreshing lowers accuracy on the first generated batch by 7.81 points and raises accuracy on the separate generated test set by 2.45 points.

Real test accuracy increases by 0.76 points on BANKING77, 1.49 on AG News, and 1.15 on TweetEval Emotion, and the paired intervals for these three tasks are above zero. On the other four tasks, the intervals include zero. The paired comparisons with fresh real batches also show small test differences, with point estimates between \(-0.41\) and \(+1.03\) points across the seven tasks (Table~\ref{tab:generated-refresh-test}).

\Needspace{10\baselineskip}
\subsection{Does refreshing help when an agent writes the code?}
\label{sec:agent-refresh}
Section~\ref{sec:public-test-feedback} showed what happens when Qwen3.8-27B sees a score from a frozen real public test. Now we give the same code-writing agent an extra score in two different ways. Both versions see results from the same fixed real validation set. They also see a score on a class-balanced batch of 48 synthetic examples, written by Qwen2.5-3B-Instruct. Both start with the same synthetic batch. The fixed version keeps using it, while the fresh version gets a disjoint batch in every later round.

On each of the five text tasks, we run 32 paired searches for 16 rounds. We keep the train sets, real validation sets, starting classifiers, code interface, retry rule, and private real test sets from Section~\ref{sec:public-test-feedback}. For each synthetic batch, the agent also sees how the starting classifier scored on those same examples. This gives the agent a reference when batches differ in difficulty. We score each selected model on the common first synthetic batch, a separate 240-example test set from the same generator, and the private real test set. Appendix~\ref{app:agent-refresh} describes how we sample the generated examples.

\begin{table}[!htbp]
\centering
\small
\setlength{\tabcolsep}{2.5pt}
\begin{tabular}{@{}lrrrr@{}}
\toprule
Task & \shortstack{First synthetic\\batch (pp)} & \shortstack{Independent\\synthetic test (pp)} & \shortstack{Independent\\real test (pp)} & \shortstack{Synthetic\\gap (pp)} \\
\midrule
BANKING77 & \(-4.10\) [\(-5.69\), \(-2.51\)] & \(-1.93\) [\(-3.13\), \(-0.72\)] & \(+0.03\) [\(-0.76\), \(0.81\)] & \(-2.17\) [\(-3.42\), \(-0.93\)] \\
AG News & \(-5.34\) [\(-7.26\), \(-3.42\)] & \(-1.09\) [\(-2.37\), \(0.18\)] & \(-0.36\) [\(-1.29\), \(0.58\)] & \(-4.24\) [\(-6.19\), \(-2.30\)] \\
SST-2 & \(-3.39\) [\(-4.97\), \(-1.80\)] & \(+0.39\) [\(-0.88\), \(1.66\)] & \(-0.48\) [\(-1.26\), \(0.29\)] & \(-3.78\) [\(-5.89\), \(-1.67\)] \\
TweetEval Emotion & \(-5.27\) [\(-7.33\), \(-3.22\)] & \(-1.20\) [\(-2.88\), \(0.48\)] & \(-0.14\) [\(-1.20\), \(0.92\)] & \(-4.08\) [\(-6.44\), \(-1.71\)] \\
CLINC150 Travel & \(-6.25\) [\(-8.33\), \(-4.17\)] & \(-2.55\) [\(-4.18\), \(-0.93\)] & \(+0.36\) [\(-0.59\), \(1.32\)] & \(-3.70\) [\(-5.51\), \(-1.88\)] \\
\bottomrule
\end{tabular}
\caption{Changes after 16 rounds when the code-writing agent sees a new synthetic batch each round instead of reusing the first batch. All columns subtract the fixed result from the fresh result. \textbf{First synthetic batch} scores both selected models on the batch shared in round one. The \textbf{independent synthetic test} contains separate examples from the same generator. The \textbf{independent real test} uses the held-out real data. The \textbf{synthetic gap} is first-batch accuracy minus independent synthetic test accuracy. Negative gap changes mean the first batch gives less of a score advantage over the independent synthetic test. Entries are in percentage points (pp), with pointwise paired 95\% \(t\)-intervals over 32 runs per task.}
\label{tab:agent-refresh}
\end{table}

Fresh batches reduce the synthetic gap on all five tasks, by 2.17 to 4.24 points after 16 rounds (Figure~\ref{fig:agent-refresh}). The reduction comes mostly from lower accuracy on the first batch. Accuracy on the independent synthetic test also falls on BANKING77 and CLINC150 Travel. For all five tasks, the confidence interval for the change in real test accuracy includes zero.

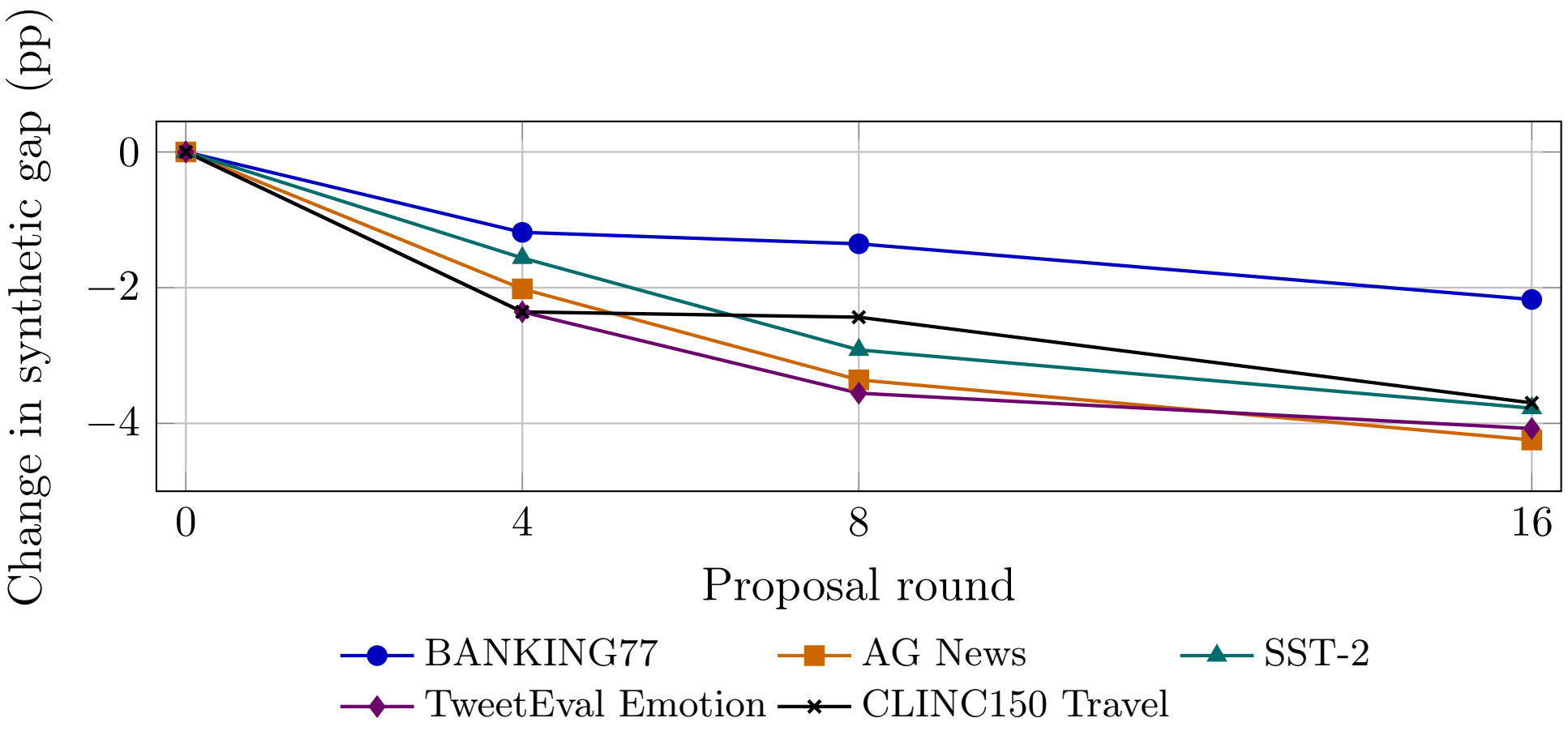
\begin{figure}[H]
\centering
\begin{tikzpicture}
\begin{axis}[width=.79\textwidth,height=4.6cm,xmin=-.35,xmax=16.35,ymin=-5,ymax=0.45,
  xtick={0,4,8,16},xlabel={Proposal round},ylabel={Change in synthetic gap (pp)},
  grid=major,tick label style={font=\small},legend columns=3,
  legend style={at={(.5,-.35)},anchor=north,font=\footnotesize,draw=none},
  legend cell align={left}]
\addplot[blue!75!black,thick,mark=*] coordinates {(0,0.000) (4,-1.185) (8,-1.354) (16,-2.174)};
\addlegendentry{BANKING77}
\addplot[orange!80!black,thick,mark=square*] coordinates {(0,0.000) (4,-2.018) (8,-3.359) (16,-4.245)};
\addlegendentry{AG News}
\addplot[teal!85!black,thick,mark=triangle*] coordinates {(0,0.000) (4,-1.562) (8,-2.917) (16,-3.776)};
\addlegendentry{SST-2}
\addplot[violet!85!black,thick,mark=diamond*] coordinates {(0,0.000) (4,-2.357) (8,-3.555) (16,-4.076)};
\addlegendentry{TweetEval Emotion}
\addplot[black,thick,mark=x] coordinates {(0,0.000) (4,-2.357) (8,-2.435) (16,-3.698)};
\addlegendentry{CLINC150 Travel}
\end{axis}
\end{tikzpicture}
\caption{Change in the synthetic gap when the code-writing agent receives a new batch each round. Each point subtracts the gap with a fixed batch from the gap with fresh batches. The gap is accuracy on the common first batch minus accuracy on the independent synthetic test set. Round zero compares the shared starting model with itself. Table~\ref{tab:agent-refresh} gives intervals for the final checkpoint.}
\label{fig:agent-refresh}
\end{figure}

\subsection{Can interpolated batches replace real feedback?}
In a separate experiment on decision trees for Wisconsin Diagnostic Breast Cancer and Wine \cite{wdbc,wine}, we interpolate between nearby records of the same class, following SMOTE \cite{smote}. We compare these batches with scoring on the whole real validation pool. In addition, we test periodic checks on real batches set aside for this purpose. At a check, the search returns to the last model confirmed on real data if the current model cannot beat it.

\begin{table}[H]
\centering
\small
\begin{tabular}{lrrrrr}
\toprule
& & \multicolumn{2}{c}{Normal generator} & \multicolumn{2}{c}{Restricted generator} \\
\cmidrule(lr){3-4}\cmidrule(lr){5-6}
Validation schedule & Rounds & WDBC (\%) & Wine (\%) & WDBC (\%) & Wine (\%) \\
\midrule
Whole real pool & 8 & 92.70 & 89.10 & 92.70 & 89.10 \\
Interpolated batches & 64 & 92.34 & 88.91 & 92.54 & 88.43 \\
Real check every 16 rounds & 64 & 92.42 & 88.34 & 92.19 & 88.71 \\
Real check every 32 rounds & 64 & 92.49 & 88.36 & 92.50 & 87.93 \\
\bottomrule
\end{tabular}
\caption{Independent test accuracy for decision trees over 128 paired splits per dataset. \textbf{WDBC} is Wisconsin Diagnostic Breast Cancer. \textbf{Whole real pool} reuses all validation records. \textbf{Interpolated batches} generates new examples each round. \textbf{Real check} uses a reserved real batch every 16 or 32 rounds and interpolation otherwise. The normal generator uses all its source records. The restricted generator keeps each source record in one subgroup with probability 0.15. Eight whole-pool rounds score as many examples as 64 small-batch rounds.}
\label{tab:tabular-refresh}
\end{table}

With restricted generation, interpolation changes test accuracy relative to the whole real pool by \(-0.16\) points on WDBC (paired 95\% interval from \(-0.55\) to \(0.23\)) and \(-0.67\) on Wine (\(-1.66\) to \(0.32\)). Both schedules score the same total number of examples over different numbers of rounds. In the hybrid schedules, each real check takes the place of one proposal and uses examples set aside from the interpolation pool. The comparison therefore measures the combined effect of these choices. See Appendix~\ref{app:tabular-refresh} for details.

\subsection{Does more diverse generated text help on real data?}
For BANKING77, we generate new validation messages for six intents. In a pilot, selecting on Qwen-generated scenarios changes accuracy on a separate set of Qwen messages by 2.28 points and on the real test set by \(-0.16\) points. Both changes are relative to the starting model. Their difference is 2.44 points (paired 95\% interval from \(-0.65\) to \(5.53\)). We recompute real test scores on a shared subset with exact text matches removed. Appendix~\ref{app:banking-refresh} gives the overlap checks and additional comparisons.

We then generate 12 messages per round, two per intent, using panels of one, two, four, or eight language models. Over 16 rounds each panel supplies 192 prompted labels, while the new-real-batch comparison uses 192 labeled development examples. Appendix~\ref{app:qwen-editors} describes a separate setup in which Qwen proposes classifier edits.

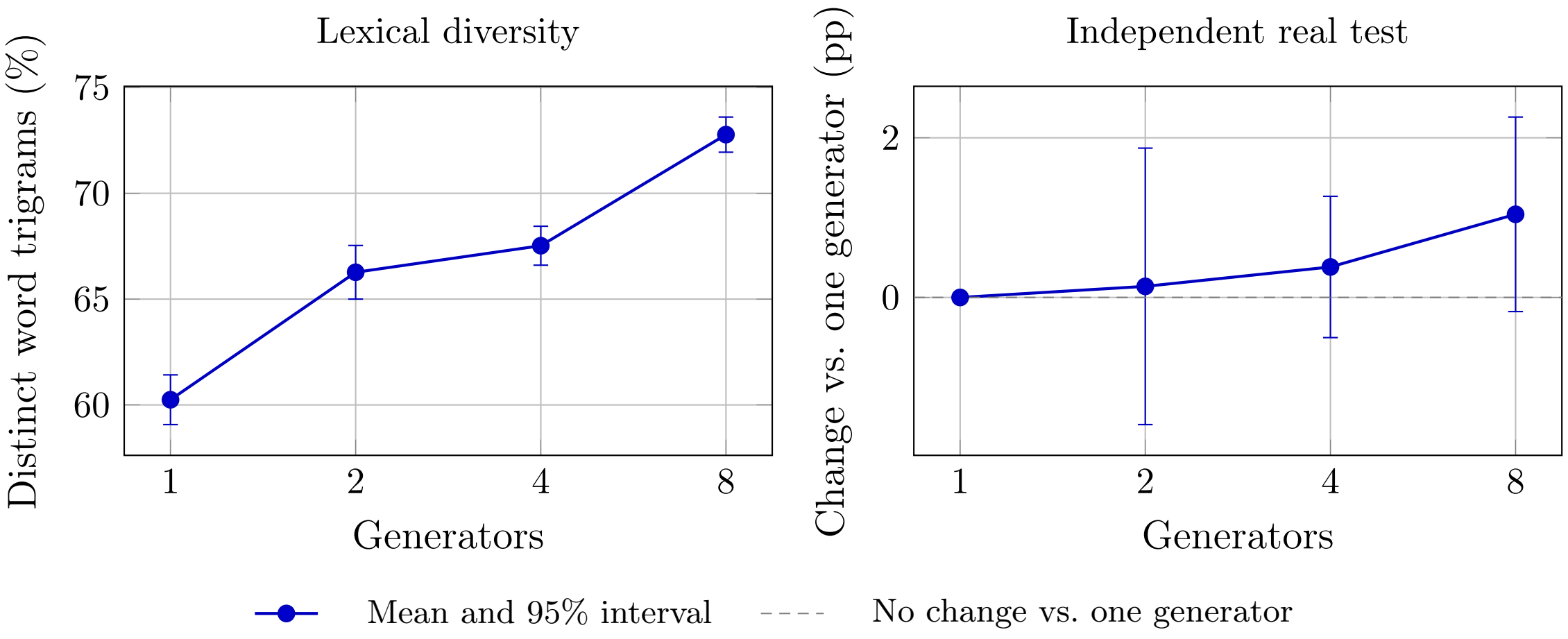
\begin{figure}[H]
\centering
\begin{tikzpicture}
\begin{groupplot}[group style={group size=2 by 1,horizontal sep=1.35cm},
  width=.47\textwidth,height=5.1cm,xmin=.75,xmax=4.25,
  xtick={1,2,3,4},xticklabels={1,2,4,8},xlabel={Generators},
  grid=major,tick label style={font=\small},title style={font=\small}]
\nextgroupplot[title={Lexical diversity},ylabel={Distinct word trigrams (\%)}]
\addplot+[blue!75!black,thick,error bars/.cd,y dir=both,y explicit] coordinates
  {(1,60.2443) +- (0,1.1746) (2,66.2680) +- (0,1.2669)
   (3,67.5230) +- (0,.9195) (4,72.7731) +- (0,.8305)};
\nextgroupplot[title={Independent real test},ylabel={Change vs.\ one generator (pp)},
  legend to name=generatorCountLegend,legend columns=2,
  legend style={font=\footnotesize,draw=none,column sep=1em},legend cell align={left}]
\addplot+[blue!75!black,thick,error bars/.cd,y dir=both,y explicit] coordinates
  {(1,0) +- (0,0) (2,.1389) +- (0,1.7317)
   (3,.3819) +- (0,.8850) (4,1.0417) +- (0,1.2184)};
\addlegendentry{Mean and 95\% interval}
\addplot[gray,densely dashed] coordinates {(.75,0) (4.25,0)};
\addlegendentry{No change vs.\ one generator}
\end{groupplot}
\node[anchor=north,yshift=-2pt] at (current bounding box.south) {\pgfplotslegendfromname{generatorCountLegend}};
\end{tikzpicture}
\caption{BANKING77 after 16 rounds over 12 paired runs. Each larger panel keeps the previous generators and adds new ones. The left panel divides the number of different three-word sequences by the total number of their occurrences. The right panel subtracts real test accuracy with one generator from test accuracy with each panel on the same split, in percentage points (pp). Error bars are pointwise 95\% \(t\)-intervals across runs.}
\label{fig:generator-count}
\end{figure}

From one to eight generators, the share of distinct three-word sequences rises from 60.24\% to 72.77\%. Mean BGE-M3 cosine similarity within each intent falls from 0.806 to 0.730, indicating more varied messages \cite{bgem3}. Real test accuracy rises from 84.48\% to 85.52\%, a change of 1.04 points (paired 95\% interval from \(-0.18\) to \(2.26\)). The difference between eight generators and new real batches is 0.42 points (\(-0.43\) to \(1.26\)). The number and identities of the generators change together.

\subsection{Do people agree with the generated labels?}
Four annotators rated 120 messages from the generator-count experiment. Each message was rated by two of them independently. They saw the English message and six intent definitions and could choose \textsc{Other} or \textsc{Unclear} and flag ambiguity. They did not see the prompted label or the generator panel.

\begin{table}[H]
\centering
\small
\begin{tabular}{lrrr}
\toprule
Generators & Raters agree & Matches prompt & Flagged ambiguous \\
\midrule
1 & 25/30 (83.3\%) & 50/60 (83.3\%) & 12/30 (40.0\%) \\
2 & 26/30 (86.7\%) & 55/60 (91.7\%) & 7/30 (23.3\%) \\
4 & 25/30 (83.3\%) & 53/60 (88.3\%) & 7/30 (23.3\%) \\
8 & 28/30 (93.3\%) & 51/60 (85.0\%) & 7/30 (23.3\%) \\
\midrule
All & 104/120 (86.7\%) & 209/240 (87.1\%) & 33/120 (27.5\%) \\
\bottomrule
\end{tabular}
\caption{Blinded human ratings of generated BANKING77 messages. \textbf{Generators} is the number of models in the panel. \textbf{Raters agree} counts messages where both annotators choose the same label. \textbf{Matches prompt} counts individual ratings that match the intent given to the generator. Each message has two ratings. \textbf{Flagged ambiguous} counts messages that either annotator marked as ambiguous.}
\label{tab:annotation}
\end{table}

Both annotators match the prompted intent on 98 messages, and neither matches it on nine. Agreement between raters is highest for the eight-generator panel. In four of its 30 messages, neither rater matches the prompt. Appendix~\ref{app:annotation} details the shared assignments and disagreements. These results apply only to this sample and these annotators.

\endgroup

\section{Discussion}
The random-label task isolates the effect of selection, because it has no signal at the population level: any rise in benchmark accuracy comes from fitting the benchmark examples. The BANKING77 search with a fixed candidate list is the simplest case of reuse on real data. The benchmark influences which model wins even when all candidates are chosen in advance. When Qwen writes the classifier code, the public scores can also affect what it proposes next. In a separate pilot with a fixed menu, Qwen kept returning to a few configurations (Appendix~\ref{app:qwen-proposer}). The scores can only steer the search among the options that the proposer actually tries.

On a finite labeled set, the Ladder rule limits score inflation but can keep a search at its starting point. Rotation spreads the feedback over more examples, but over time the search can still adapt to the pool. A generator can supply new examples each round. In the BANKING77 audit, even the most varied panel supplied some messages that neither annotator assigned to the prompted intent.

The text experiments use small validation batches and an independent test sample from each task's official split. Some of these samples are shared between experiments. The paired intervals show how the differences vary across runs given the test examples. The code-writing agent can use only a limited set of classifier operations. The observed effects also depend on the test set size, not only on the search and its feedback.

\section{Conclusion}
Eight rounds were enough to raise the benchmark score from 48.93\% to 57.13\% on the random-label task, with one bit of feedback per round. In the structured task, selecting on the frozen benchmark raised its own score by 5.27 points relative to selecting on a separate validation set, with little change on the independent test. Even when the Qwen agent already had validation scores, showing public test scores widened the public--private gap on four of five tasks.

On a fixed validation set, Ladder limited score inflation at the cost of fewer accepted model changes. Rotation lowered the gap on the first batch but not on the whole pool.

Fresh synthetic batches reduced the score advantage on the first batch. With random proposals, drawing fresh synthetic batches instead of reusing the first batch improved real test accuracy on three of seven tasks. For the code-writing agent, all five intervals for changes in real test accuracy included zero.

When we can draw and label independent examples from the target distribution, we can use successive batches for validation and draw a test set after choosing the model. If this new score leads to another change of the model, the final test needs another fresh draw. When the generator approximates real data, the final test should use independent real examples.

\paragraph{Code and data availability.}
We will make the experiment code, run configurations, and result files publicly available upon approval.

\clearpage
\appendix
\section{Benchmark reuse experiments}
\label{app:transformer-setup}
\subsection{Transformer task and 256-round search}
An input consists of eight tokens drawn uniformly from an alphabet of eight symbols. In the structured task, the label depends on whether most tokens have a value below four. Ties are broken by the first token, and 10\% of the labels are flipped at random. In the random-label task, each label is a fair coin flip.

In each round, we randomly change one of the following: Transformer width, depth, learning rate, dropout or initialization seed. We train each new configuration from scratch for 50 optimizer steps and reuse the trained model if it is proposed again. We run 64 paired searches per condition. In one setting the train set and each validation batch contain 32 examples, and in the other they contain 128. The independent test set contains 4,096 examples in both settings. The fresh-batch search sees no feedback from \(B\).

\subsection{BANKING77 sampling and paired contrasts}
\label{app:banking-reuse}
In each of the 128 paired runs, we sample 24 training examples per intent and two examples per intent for each validation batch. We draw the train set, the benchmark and the 32 fresh batches without replacement from the development partition. Each round scores two models on 12 examples. In total, the fixed search needs 12 labeled examples and the fresh search needs 384. All four variants start from the same model and use the same 240 official test examples, with no normalized duplicates from the development partition.

To fix the candidate list in advance, we take a random walk over the analyzer, n-gram range, regularization and term-frequency settings. This list, used by both validation schedules, contains on average 20.45 distinct candidates. When each proposal edits the current winner, the fixed search tries 9.69 distinct candidates and the fresh search tries 14.88.

\begin{table}[!htbp]
\centering
\small
\begin{tabular}{lrr}
\toprule
Candidate proposals & Round 32 (pp) & Mean over rounds 1--32 (pp) \\
\midrule
List set in advance & 6.58 [5.50, 7.66] & 6.09 [5.38, 6.81] \\
Adaptive proposals & 6.44 [5.15, 7.74] & 6.22 [5.37, 7.07] \\
\bottomrule
\end{tabular}
\caption{BANKING77 benchmark--test gap with fixed batches minus the gap with fresh batches. The second column gives the difference at round 32. The third averages the round-by-round differences within each run. Values are in percentage points (pp) with paired 95\% \(t\)-intervals.}
\label{tab:banking-reuse-contrasts}
\end{table}

\subsection{Direct-fit Transformer results by round and setting}
\label{app:direct-fit}
Each setting is run 48 times. Within each run, the three searches share an independent test set of 4,096 examples. They can make the same types of edits and fit each new model for the same number of optimizer steps. We use the final score of the direct-fit search on \(B\) as the reference for all rounds in that setting.

\begin{table}[!t]
\centering
\small
\setlength{\tabcolsep}{4.5pt}
\begin{tabular}{rrrrrrrrrrr}
\toprule
& & & \multicolumn{3}{c}{\shortstack{Train on \(T\)\\Same validation batch}}
& \multicolumn{3}{c}{\shortstack{Train on \(T\)\\New batch each round}}
& \multicolumn{2}{c}{\shortstack{Direct fit\\Train and select on \(B\)}} \\
\cmidrule(lr){4-6}\cmidrule(lr){7-9}\cmidrule(lr){10-11}
\(n\) & Updates & Round & On \(B\) & Test & Gain share & On \(B\) & Test & Gain share & On \(B\) & Test \\
\midrule
\multicolumn{11}{l}{\textit{Progress over the rounds}} \\
64 & 200 &  0 & 73.24 & 72.36 &  0.0 & 73.24 & 72.36 & 0.0 & 99.54 & 72.56 \\
64 & 200 &  8 & 78.29 & 73.79 & 18.9 & 73.86 & 74.13 & 2.3 & 99.97 & 72.17 \\
64 & 200 & 16 & 79.59 & 74.25 & 23.7 & 74.28 & 74.73 & 3.9 & 100.00 & 72.16 \\
64 & 200 & 32 & 80.96 & 74.85 & 28.8 & 74.32 & 75.29 & 4.0 & 100.00 & 72.16 \\
64 & 200 & 64 & 81.35 & 75.12 & 30.3 & 75.52 & 75.04 & 8.5 & 100.00 & 72.16 \\
\addlinespace
\multicolumn{11}{l}{\textit{Other settings at round 64}} \\
 32 & 50 & 64 & 81.12 & 73.05 & 32.7 & 73.63 & 73.11 & 6.0  & 100.00 & 68.08 \\
 64 & 50 & 64 & 82.19 & 76.16 & 26.7 & 76.30 & 76.13 & 1.1  & 99.06  & 72.41 \\
128 & 50 & 64 & 81.95 & 78.05 & 32.2 & 78.06 & 78.32 & 7.8  & 92.79  & 76.88 \\
256 & 50 & 64 & 82.04 & 79.75 & 38.3 & 79.81 & 80.04 & 10.6 & 87.01  & 80.07 \\
\bottomrule
\end{tabular}
\caption{Transformer accuracy on the frozen benchmark \(B\) and on the independent test set. The first two groups train on \(T\) and select on \(B\) every round or on a new batch each round. Direct fit trains and selects on \(B\). \(n\) is the size of the train set and of each validation batch. Updates are optimizer steps per model. Round 0 shows the trained starting models. The gain share is 0\% at the starting score on \(B\) and 100\% at the round-64 direct-fit score on \(B\).}
\label{tab:direct-fit}
\end{table}

\subsection{Additional Transformer and rule-model checks}
\label{app:rule-checks}
In this Transformer sweep, we fit each candidate for 50 AdamW steps on 1,024 examples and test on 4,096 independent examples. The \(\epsilon\)-greedy proposer uses earlier validation gains to choose which type of edit to try next. With fixed validation and 96 paired runs per setting, the round-64 gap falls from 10.54 to 2.08 points as the batch size grows from 16 to 256. Table~\ref{tab:transformer} gives the results for batches of 32. With uniform proposals (\(\epsilon=1\)), the fixed-batch gap at that size is 8.53 points.

\begin{table}[t]
\centering
\begin{tabular}{lrrr}
\toprule
Validation schedule & Validation (\%) & Test (\%) & Gap (pp) \\
\midrule
Fixed & 86.36 & 78.95 & 7.41 \\
Rotating, four batches & 82.58 & 79.42 & 3.16 \\
Fresh & 81.35 & 79.56 & 1.78 \\
\bottomrule
\end{tabular}
\caption{Mean Transformer accuracy after 64 rounds with 32 examples per validation batch. The schedules reuse one batch, cycle through four, or draw a new batch each round. The gap is accuracy on the last validation batch minus independent test accuracy, in percentage points (pp) before rounding.}
\label{tab:transformer}
\end{table}

The rule model predicts one binary label for each of 32 groups. We can compute its best score on \(B\) by choosing the majority label in each group. We run 2,000 paired trials, with 128 examples each in \(T\) and \(B\). When the label follows group parity with probability 0.7, eight randomly ordered rule changes recover 24.2\% of the direct-fit gain with a fixed benchmark and 2.8\% with fresh batches. A proposer that sees the benchmark and tries the largest gains first recovers 93.2\% in eight rounds. With random labels, both fixed-benchmark proposers reach the direct-fit score by round 32 and stay at 50\% population accuracy.

For given \(T\) and \(B\), let \(g_i\geq 0\) be the gain from flipping rule \(i\) on \(B\), set to zero if the flip does not improve the score. The groups are disjoint, so the gains add. If we try \(k\) of the \(G\) rules in a uniformly random order, each rule has probability \(k/G\) of being tried and the expected gain is \((k/G)\sum_i g_i\). A proposer with access to \(B\) can collect the \(k\) largest gains first. Direct fitting collects all of \(\sum_i g_i\). For independent random labels, all schedules have population accuracy \(1/2\).

\subsection{Code-writing procedure and test-score disclosure}
\label{app:public-test-feedback}
We draw disjoint, class-balanced train, validation and public test sets from each dataset's development partition. Both agents get the same task and code interface, along with the code and scores for their earlier successful proposals. We add the public test score to the feedback in one version. After the agents have made all their choices, we score the selected models on examples from the official test partitions. The private test sizes are 240 for BANKING77, 800 for AG News, 1,816 for SST-2, 1,420 for TweetEval Emotion and 180 for CLINC150 Travel.

The starting model is logistic regression on word unigrams. The agent can write a pipeline with one or two TF--IDF vectorizers and choose logistic regression, a linear SVM, multinomial naive Bayes or complement naive Bayes. It can change the feature type, n-gram range and other vectorizer settings, as well as regularization or smoothing where applicable. The evaluator builds the classifier from the proposed expression and checks for duplicates by comparing vectorizer and estimator settings, including defaults. It returns an error if the pipeline has already been tried or cannot be fitted.

In early runs the agents sometimes kept submitting the same pipeline, so we allow retries. The first attempt in each round uses greedy decoding. If the evaluator rejects a proposal, the agent sees the rejected proposal and can try up to four more times at temperature 0.65. A model is added to the history only when the agent submits a new pipeline that trains successfully.

\begin{figure}[!htb]
\centering
\begin{tikzpicture}
\begin{groupplot}[
  group style={group size=2 by 1,horizontal sep=1.1cm},
  width=.45\textwidth,height=4.3cm,xmin=-.6,xmax=24.6,ymin=-1.05,ymax=5.1,
  xtick={0,4,8,16,24},ytick={-1,0,1,2,3,4,5},xlabel={Proposal round},
  grid=major,tick label style={font=\small},title style={font=\small}]
\nextgroupplot[title={BANKING77},ylabel={Effect of showing public scores (pp)},
  legend to name=qwenTestScoreLegend,legend columns=3,
  legend style={font=\footnotesize,draw=none,column sep=1em}]
\addplot[blue!75!black,thick,mark=*] coordinates {(0,0) (4,2.669) (8,3.385) (16,3.906) (24,3.451)};
\addlegendentry{Public test accuracy}
\addplot[orange!85!black,thick,densely dashed,mark=square*] coordinates {(0,0) (4,-.182) (8,-.625) (16,-.469) (24,-.208)};
\addlegendentry{Private test accuracy}
\addplot[black,thick,densely dotted,mark=triangle*] coordinates {(0,0) (4,2.852) (8,4.010) (16,4.375) (24,3.659)};
\addlegendentry{Public--private gap}
\nextgroupplot[title={AG News}]
\addplot[blue!75!black,thick,mark=*] coordinates {(0,0) (4,4.557) (8,4.622) (16,4.167) (24,4.622)};
\addplot[orange!85!black,thick,densely dashed,mark=square*] coordinates {(0,0) (4,1.172) (8,1.031) (16,1.570) (24,1.508)};
\addplot[black,thick,densely dotted,mark=triangle*] coordinates {(0,0) (4,3.385) (8,3.591) (16,2.596) (24,3.115)};
\end{groupplot}
\node[anchor=north,yshift=-2pt] at (current bounding box.south) {\pgfplotslegendfromname{qwenTestScoreLegend}};
\end{tikzpicture}
\caption{Effect of adding the public test score to the feedback for Qwen3.8-27B. The change in the gap is the change in accuracy on the frozen public test minus the change on the independent private test. The searches share the model at round zero.}
\label{fig:public-test-feedback}
\end{figure}
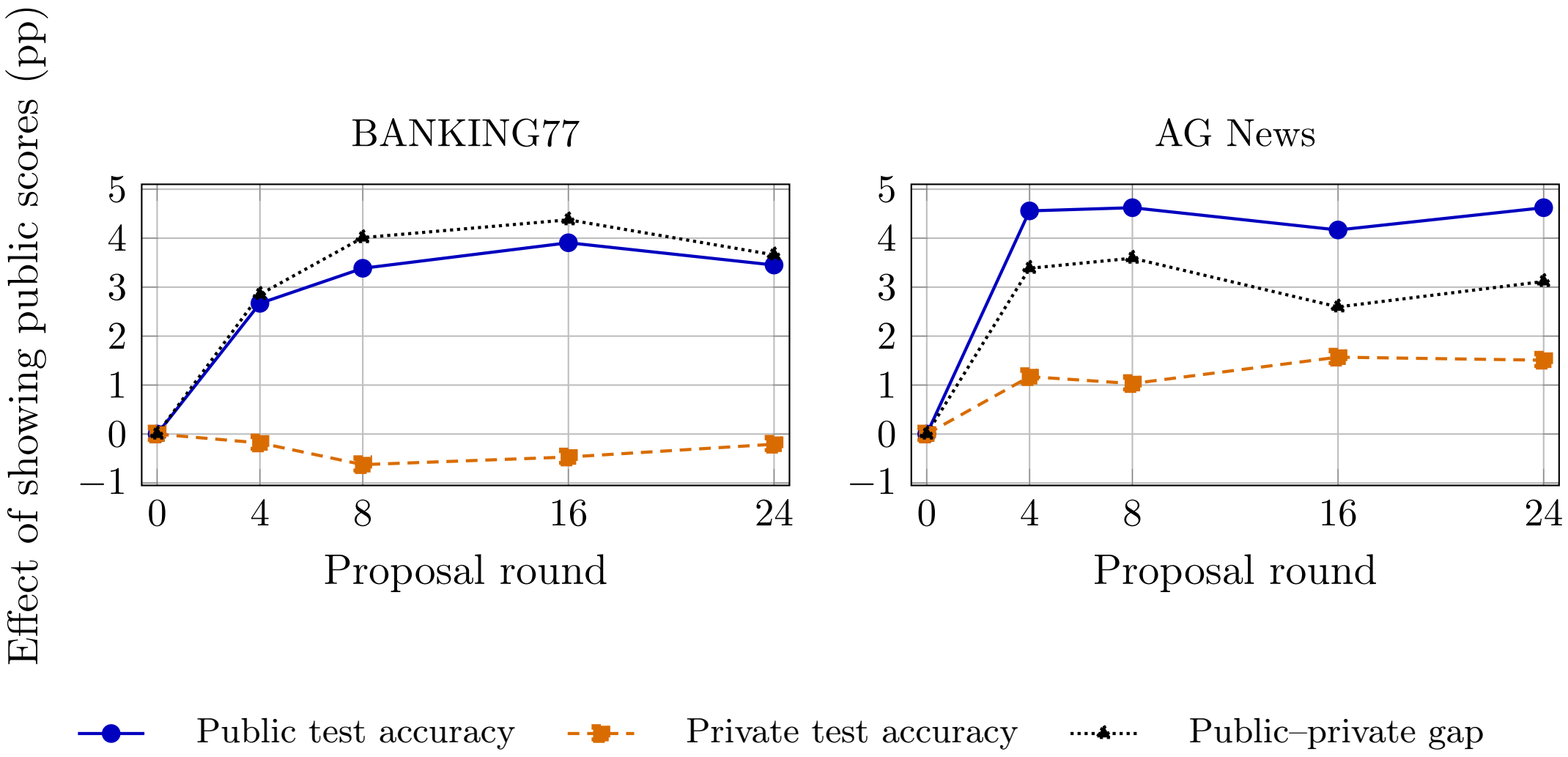

At rounds 4, 8 and 16, we separately ask the agent to choose among the fitted models, including the starting model. Later proposals are based only on the history of experiments. We continue to round 24 on BANKING77 and AG News (Table~\ref{tab:public-test-feedback} and Figure~\ref{fig:public-test-feedback}). For Qwen2.5-3B-Instruct \cite{qwen25-editor}, the intervals for the change in the gap at round 24 include zero on both tasks.

We also compare how much the gap changes for the two agents. Showing the public score increases it by 2.97 points more for Qwen3.8-27B than for Qwen2.5-3B-Instruct on BANKING77 (paired 95\% interval from 1.10 to 4.84). The difference on AG News is 2.15 points (\(-0.03\) to \(4.34\)). This comparison is only exploratory. The agents differ in model family and size, and fit different numbers of new pipelines under the same retry limit.

\begin{table}[!htbp]
\centering
\small
\setlength{\tabcolsep}{4.5pt}
\begin{tabular}{llrrr}
\toprule
Task & Agent & Public test (pp) & Private test (pp) & Gap (pp) \\
\midrule
BANKING77 & 3B  & \(+1.37\) [\(0.09\), \(2.64\)] & \(+0.68\) [\(-0.16\), \(1.51\)] & \(+0.69\) [\(-0.58\), \(1.96\)] \\
BANKING77 & 27B & \(+3.45\) [\(2.05\), \(4.85\)] & \(-0.21\) [\(-0.89\), \(0.47\)] & \(+3.66\) [\(2.01\), \(5.31\)] \\
AG News & 3B  & \(+1.17\) [\(-0.27\), \(2.61\)] & \(+0.21\) [\(-0.56\), \(0.98\)] & \(+0.96\) [\(-0.43\), \(2.35\)] \\
AG News & 27B & \(+4.62\) [\(2.52\), \(6.73\)] & \(+1.51\) [\(0.68\), \(2.34\)] & \(+3.11\) [\(1.30\), \(4.93\)] \\
\bottomrule
\end{tabular}
\caption{Effect of showing public test scores in addition to validation scores after 24 rounds. We score both chosen models on the same public and private test sets. The gap is public minus private accuracy. 3B and 27B denote Qwen2.5-3B-Instruct and Qwen3.8-27B. Values are in percentage points (pp) with pointwise paired 95\% \(t\)-intervals over 32 runs.}
\label{tab:public-test-feedback}
\end{table}

\Needspace{10\baselineskip}
\section{Experiments with fresh validation batches}
\label{app:validation-refresh}

\subsection{Replacing a fixed set in the Transformer task}
\label{app:replacement-details}
We use the structured labels from Appendix~\ref{app:transformer-setup}. In each of 48 paired runs, we draw 64 examples each for \(T\), \(V\) and \(B\), and 4,096 for \(A\). The four searches select on \(V\), on all of \(T\), on all of \(B\), or on 64 independent draws each round. Every search scores the same number of examples per proposal. We fit new configurations for 50 optimizer steps and reuse fitted models for repeat proposals. We count example evaluations, but we did not systematically measure generation time or training compute.

\subsection{Validation with different pool sizes}
\label{app:finite-pool}
We test pools of four, eight or sixteen batches of 32 examples, and a pool of eight batches of 64. Each setting has 48 paired runs of 64 rounds. The train set is the size of one batch, and the independent test set contains 4,096 examples. For the direct-fit reference, we train and select on the first batch and use its final score there to calculate the gain share (Section~\ref{sec:method}).

\begin{table}[H]
\centering
\small
\begin{tabular}{rrrrrr}
\toprule
& & \multicolumn{4}{c}{Share of direct-fit gain on first batch (\%)}\\
\cmidrule(lr){3-6}
Batches in pool & Examples per batch & Fixed & Rotate & Resample & New batches\\
\midrule
4  & 32 & 35.3 & 16.6 & 19.6 & 2.6 \\
8  & 32 & 35.3 & 8.5  & 8.5  & 2.6 \\
16 & 32 & 35.3 & 6.3  & 4.8  & 2.6 \\
8  & 64 & 29.9 & 5.9  & 11.7 & 7.2 \\
\bottomrule
\end{tabular}
\caption{Share of the direct-fit gain on the first batch after 64 Transformer rounds. Fixed reuses the first batch, rotation cycles through the pool, and resampling draws a batch-sized subset from the pool each round. The new-batch search draws from the simulator outside the pool.}
\label{tab:finite-pool-other}
\end{table}

\begin{table}[H]
\centering
\small
\begin{tabular}{llrrl}
\toprule
Pool & Schedule & Test (\%) & Pool--test gap (pp) & Change in gap (pp) \\
\midrule
4 batches of 32 & Fixed    & 72.43 & 1.80 & Reference \\
                 & Rotate   & 71.88 & 2.52 & \(0.71\) [\(-0.29\), \(1.71\)] \\
                 & Resample & 72.13 & 3.42 & \(1.62\) [\(0.66\), \(2.57\)] \\
\addlinespace
8 batches of 32 & Fixed    & 72.43 & 0.79 & Reference \\
                 & Rotate   & 71.80 & 0.93 & \(0.14\) [\(-0.59\), \(0.87\)] \\
                 & Resample & 71.25 & 1.20 & \(0.41\) [\(-0.43\), \(1.24\)] \\
\addlinespace
16 batches of 32 & Fixed    & 72.43 & 0.25 & Reference \\
                  & Rotate   & 71.31 & 0.27 & \(0.02\) [\(-0.52\), \(0.56\)] \\
                  & Resample & 71.29 & 0.26 & \(0.02\) [\(-0.51\), \(0.54\)] \\
\addlinespace
8 batches of 64 & Fixed    & 76.19 & 0.85 & Reference \\
                 & Rotate   & 76.35 & 0.67 & \(-0.18\) [\(-0.72\), \(0.37\)] \\
                 & Resample & 76.74 & 0.69 & \(-0.16\) [\(-0.66\), \(0.34\)] \\
\bottomrule
\end{tabular}
\caption{Whole-pool and independent test results after 64 rounds, over 48 paired runs per setting. The pool--test gap is accuracy on the whole pool minus test accuracy. The last column gives the change from fixed reuse within the same pool, with paired 95\% \(t\)-intervals. Both gaps are in percentage points (pp).}
\label{tab:finite-pool-gap}
\end{table}

\subsection{Fixed and fresh batches across tasks}
\label{app:generated-refresh}
The text tasks use six intents from BANKING77 \cite{banking77}, four AG News topics \cite{agnews}, binary movie-review sentiment from the Stanford Sentiment Treebank \cite{sst}, six travel intents from CLINC150 \cite{clinc150} and four emotions from TweetEval \cite{tweeteval}. For each run, we draw disjoint, class-balanced samples from the development data for training and real feedback. We sample generated texts at temperature 0.90 and check for exact matches after normalization against the development examples and earlier generated examples in the same run. On BANKING77 and AG News, we add the fixed real run by replaying the proposal draws used in the original three searches.

We generate a separate, label-balanced test set of 240 texts per task and check it against the development data and all generated feedback texts using the same exact-match check. For CLINC150, the generator ran out of retries one example short, so we used a new seed to finish the test set. Within each task, all runs share the real test examples. There are 240 for BANKING77, 800 for AG News, 1,816 for SST-2, 180 for CLINC150 Travel and 1,420 for TweetEval Emotion. For AG News we exclude 240 examples inspected in an earlier experiment, then draw 200 official test examples per class.

For WDBC we use 256 training, 128 interpolation and 185 real test examples. For Wine the sizes are 72, 64 and 42. We split the interpolation pool into disjoint batches for real feedback. After selection, we draw 512 synthetic test examples using the same interpolation procedure and source pool as for synthetic validation.

\begin{table}[H]
\centering
\small
\begin{tabular}{lrrrrr}
\toprule
& \multicolumn{2}{c}{Real feedback} & \multicolumn{2}{c}{Synthetic feedback} & \\
\cmidrule(lr){2-3}\cmidrule(lr){4-5}
Task & Fixed & Fresh & Fixed & Fresh & \shortstack{Fresh synthetic minus\\fresh real (pp)} \\
\midrule
BANKING77 & 85.73 & 85.99 & 85.22 & 85.98 & \(-0.01\) [\(-0.85\), \(0.82\)] \\
AG News & 71.62 & 71.60 & 71.14 & 72.63 & \(+1.03\) [\(0.02\), \(2.05\)] \\
SST-2 & 61.26 & 61.57 & 61.26 & 61.58 & \(+0.01\) [\(-0.46\), \(0.48\)] \\
CLINC150 Travel & 96.61 & 96.85 & 97.52 & 97.84 & \(+0.98\) [\(0.60\), \(1.37\)] \\
TweetEval Emotion & 39.30 & 40.22 & 39.98 & 41.14 & \(+0.92\) [\(-0.24\), \(2.07\)] \\
WDBC & 92.55 & 92.61 & 92.40 & 92.45 & \(-0.16\) [\(-0.54\), \(0.22\)] \\
Wine & 87.87 & 88.26 & 87.85 & 87.85 & \(-0.41\) [\(-1.36\), \(0.54\)] \\
\bottomrule
\end{tabular}
\caption{Mean independent real test accuracy (\%) after selection. Real feedback comes from the development data. Synthetic feedback comes from Qwen for text and from interpolation for Wisconsin Diagnostic Breast Cancer (WDBC) and Wine. Fixed reuses the first batch and fresh uses a new batch each round. The last column compares the two fresh searches in percentage points (pp) before rounding, with pointwise paired 95\% \(t\)-intervals.}
\label{tab:generated-refresh-test}
\end{table}

\subsection{Sampling synthetic feedback for the code-writing agent}
\label{app:agent-refresh}
We pool the texts generated for the experiment in Appendix~\ref{app:generated-refresh}, deduplicate them by normalized text and remove the real development texts and the 240 reserved synthetic test examples. Within each run, we draw 16 disjoint, class-balanced batches of 48 examples. The fixed search uses the first batch throughout. The fresh search uses each batch once. The same archive texts may appear in different runs.

Both agents get the same prompt format. For each completed proposal we record the code, the real validation score and two scores on the current synthetic batch, one for the candidate and one for the starting model. After the search, we score the models chosen at rounds 4, 8 and 16 on both independent test sets. The pointwise intervals use paired differences across runs, given the archive and the two test sets.

\subsection{Tabular interpolation and real checks}
\label{app:tabular-refresh}
In the WDBC pilot \cite{wdbc}, we edit decision-tree hyperparameters over 64 rounds. Each of the 96 paired splits has 256 training examples, a validation pool of 128 and an independent test set of 185. Each round scores both models on 16 examples. Following the interpolation principle of SMOTE \cite{smote}, we pick an anchor uniformly and interpolate toward a same-class neighbor selected by distance in standardized feature space.

We compare fixed and rotating real batches with fresh interpolated batches and two hybrids. The hybrids use one reserved real batch every 16 or 32 rounds and interpolate in the other rounds. Before generating any examples, they reserve 64 or 32 real examples, respectively, from the 128-example pool. Each reserved batch is used once. After selection we score the models on the independent test set and count accepted edits that reduced test accuracy. We also measure how far the selected model falls below the best model tried in the same run.

Interpolated batches give the highest mean test accuracy in this pilot (92.64\%). Neither hybrid improves on this mean, although both use part of the real validation budget for periodic checks. These results describe repeated splits of a single dataset. Across the 96 splits, the fixed search accepts 62 changes and the synthetic search accepts 657. The best-seen score in Table~\ref{tab:real-hybrid} depends on the models that each search tried. We compute it after selection.

\begin{table}[H]
\centering
\begin{tabular}{lrrr}
\toprule
Schedule & Test accuracy (\%) & Accepted with test loss (\%) & Best-seen gap (pp) \\
\midrule
Fixed & 91.97 & 45.2 & 2.48 \\
Rotating & 92.21 & 45.4 & 2.57 \\
Synthetic & 92.64 & 43.8 & 2.14 \\
Hybrid 16 & 92.05 & 46.4 & 2.75 \\
Hybrid 32 & 92.40 & 43.5 & 2.47 \\
\bottomrule
\end{tabular}
\caption{Decision-tree pilot after 64 rounds. Rotation cycles through eight real batches. Test accuracy is the mean on the independent real test set. The third column counts the percentage of accepted edits that reduce test accuracy. The last column gives the mean difference between the best test accuracy seen in each run and the final model's accuracy, in percentage points (pp).}
\label{tab:real-hybrid}
\end{table}

For the follow-up, we use 128 paired splits per dataset. The train set, validation pool and validation batches contain 256, 128 and 16 examples for WDBC and 72, 64 and 8 for Wine. Four real checks at a 16-round interval leave 60 rounds for proposals. Two checks at a 32-round interval leave 62. The generator draws from the part of the pool that was not reserved for checks.

To restrict its source, we split the records at the training median of the first feature. We keep each source record in the upper half with probability 0.15. The restriction applies only to the generator source.

Scoring both models on the whole pool uses eight times as many examples per round. Table~\ref{tab:tabular-refresh} therefore compares eight whole-pool rounds with 64 small-batch rounds. If we run all 64 rounds on the whole pool, test accuracy reaches 92.71\% on WDBC and 91.09\% on Wine.

We also try using the reserved real batches for ordinary proposal rounds. In those rounds the search compares a new candidate with the current classifier. A periodic check compares the current model with the last one confirmed on real data. With the restricted generator, the best observed results for the ordinary-round hybrid are 92.74\% on WDBC (one real batch every 32 rounds) and 88.76\% on Wine (every 16 rounds). On the underrepresented subgroup, restricting the generator changes test accuracy under synthetic-only validation from 89.18\% to 89.56\% on WDBC and from 89.12\% to 89.03\% on Wine.

\subsection{Additional comparisons on BANKING77}
\label{app:banking-refresh}
\paragraph{Text overlap.}
We lowercase the messages and compare their alphanumeric tokens with those in the official test set. One exact match occurs in the straightforward-prompt corpus and enters 41 of the 48 synthetic-only searches. In the online pilot we find one match in a paraphrase batch and another in the Qwen-generated audit set. We keep the original searches and rescore the selected models after removing the overlaps from the real test set. This leaves 239 test examples for both fixed-corpus comparisons and 238 for all four online schedules. The check finds no matches among the 9,216 messages from the generator-count experiment.

\paragraph{Prompt wording.}
We use Qwen2.5-3B-Instruct to write two corpora of 1,536 messages for six BANKING77 intents. The straightforward prompt asks for messages that clearly express the target intent. The boundary prompt asks for wording close to a paired intent while keeping the target intent clear. We rank the same prespecified classifiers by their scores on synthetic and real examples. The mean Kendall rank correlation over 48 splits is 0.219 for straightforward prompts and 0.089 for boundary prompts.

\begin{table}[H]
\centering
\small
\begin{tabular}{lrr}
\toprule
Validation feedback & Straightforward prompts (\%) & Boundary prompts (\%) \\
\midrule
Generated batches only & 85.97 & 85.74 \\
Real check every 16 rounds & 85.97 & 86.18 \\
Real check every 32 rounds & 86.06 & 85.64 \\
Rotate through real batches & 85.97 & 85.97 \\
Whole real pool & 86.16 & 86.16 \\
\bottomrule
\end{tabular}
\caption{Accuracy on the 239 shared BANKING77 test examples after 64 rounds, over 48 splits. Within a split, synthetic batches are disjoint draws from a fixed corpus. At a real check, we use a reserved batch to compare the current model with the last model confirmed on real data. The whole-pool schedule uses all 120 real examples each round. The other schedules use batches of 18. Both prompt conditions share the two real-only runs.}
\label{tab:banking-refresh-offline}
\end{table}

Compared with synthetic batches alone, a real check every 16 rounds changes mean test accuracy by 0.44 points with boundary prompts (paired 95\% interval from \(-0.10\) to \(0.97\)) and by \(-0.01\) points with straightforward prompts. Both comparisons use the same number of example evaluations. Reusing the whole real pool takes more evaluations per round.

\paragraph{Generating examples during the search.}
In this eight-run pilot, Qwen 3B writes 12 new validation examples before each of 16 rounds. It either paraphrases a development example or writes a message from an intent definition and a sampled context alone. We score saved models on separate Qwen and Mistral 7B test examples and on the common real test set after removing the overlaps. After two runs, the generator ran out of retries for one label. We raised the retry limit for the remaining six runs and kept the test sets fixed.

\begin{table}[H]
\centering
\small
\begin{tabular}{lrrr}
\toprule
Validation source & Qwen test (pp) & Mistral test (pp) & Real test (pp) \\
\midrule
Qwen paraphrases & 0.07 & 0.13 & -0.21 \\
Qwen scenarios & 2.28 & 0.46 & -0.16 \\
Fixed real batch & 1.17 & 0.85 & 0.32 \\
New real batches & 0.20 & -0.78 & 0.42 \\
\bottomrule
\end{tabular}
\caption{Mean accuracy change from the starting model to round 16 over eight paired runs, in percentage points (pp). Scenarios start from an intent and a sampled context. Real validation uses the same 12 examples or 12 new ones each round. Qwen and Mistral write separate test sets. The real test uses the 238 BANKING77 examples left after the overlap check.}
\label{tab:banking-refresh-online}
\end{table}

In a separate experiment with 12 paired runs, raising the sampling temperature from 0.90 to 1.15 changes final real test accuracy by 0.49 points (paired 95\% interval from \(-0.20\) to \(1.17\)). We average the difference over the one- and two-generator settings.

\paragraph{Generator mixtures and similarity.}
We start with Qwen2.5-3B-Instruct and add Mistral-7B-Instruct-v0.3 to make the two-model panel. The four-model panel also includes SmolLM2-1.7B-Instruct and Phi-3.5-mini-instruct. For the eight-model panel, we add Qwen2.5-0.5B-Instruct, Qwen2.5-1.5B-Instruct, Qwen3-1.7B and TinyLlama-1.1B-Chat-v1.0. We sample at temperature 0.90 and retry at 1.05 after ten failed attempts. Nine of the 2,304 accepted messages in the eight-model panel came from the higher temperature.

We represent all 9,216 messages with normalized dense BGE-M3 vectors \cite{bgem3}. For each run, panel and prompted intent, we average cosine similarity over distinct pairs. We also find each message's closest other message and average those similarities. We then average both measures over six intents and 12 paired runs. Going from one to eight generators lowers the pairwise mean by 0.0755 (paired 95\% interval for the change from \(-0.0815\) to \(-0.0695\)) and the closest-message mean by 0.0521 (\(-0.0567\) to \(-0.0475\)).

\begin{table}[H]
\centering
\small
\begin{tabular}{lrrrr}
\toprule
Generators & \shortstack{Distinct word\\trigrams (\%)} & \shortstack{Mean\\cosine} & \shortstack{Closest-message\\cosine} & \shortstack{Real test\\(\%)} \\
\midrule
1 & 60.24 & 0.806 & 0.918 & 84.48 \\
2 & 66.27 & 0.777 & 0.893 & 84.62 \\
4 & 67.52 & 0.768 & 0.883 & 84.86 \\
8 & 72.77 & 0.730 & 0.866 & 85.52 \\
\bottomrule
\end{tabular}
\caption{Results over 12 paired runs as more generators are added. The trigram percentage divides the number of distinct word trigrams by their total occurrences. Both cosine measures compare messages with the same prompted intent. The last column gives final accuracy on the independent BANKING77 test set.}
\label{tab:banking-generator-count-details}
\end{table}

\subsection{Human audit design and disagreements}
\label{app:annotation}
For each panel we sample five messages per intent, which gives 30 messages. Two annotators label each message independently. Each of the four annotators rates 15 messages per panel, and each pair shares 20 messages. All 240 ratings are complete. The ratings share messages and annotators, which matters when estimating uncertainty.

Krippendorff's \(\alpha\) for nominal labels is 0.846. Both annotators match the prompted intent on 98 messages, one matches on 13, and neither matches on nine. The lowest agreement with the prompt is for \textsc{Transfer not received}, with 27 matches out of 40 ratings. In five messages, one annotator chooses that intent and the other chooses \textsc{Other}, the most common disagreement.

\subsection{Qwen as the classifier editor}
\label{app:qwen-editors}
We generate English support requests from templates for refund, cancellation, shipping and billing. Each request contains a target and a distractor intent. Each trial uses 256 training texts, a fixed benchmark of 32, independent fresh batches of 32 and a shared test set of 1,024. Across 12 paired trials of 16 rounds, Qwen2.5-0.5B-Instruct chooses edits to a TF--IDF and logistic regression pipeline. The menu lets it change the analyzer, n-gram range, regularization or term-frequency transform. With either fixed or fresh batches, Qwen sees recent aggregate results. In the example-visible version it also sees up to six current errors and their labels.

When Qwen sees examples of errors, the fixed search scores 75.78\% on \(B\) and 69.26\% on \(A\). The fresh search scores 74.74\% and 72.21\%, a test gain of 2.95 points (approximate paired 95\% \(t\)-interval from \(-1.68\) to \(7.58\)). All four searches score above the 69.79\% achieved by fitting the default pipeline on \(B\). We report raw scores here because that reference fits a single configuration on a smaller set.

\paragraph{Generated requests and a matched direct fit.}
We add a corpus of 1,024 support requests from Qwen2.5-3B-Instruct, 256 per intent. The prompts set the label and vary the context and writing style. We filter the texts by format and length and remove duplicates after normalization. The train set, fixed batch, fresh batches and test set are disjoint within each run. Runs can share texts because they draw from the same corpus. The template generator still assigns the distractor label with probability 12\%. The two sources thus differ in wording, label noise and task difficulty.

We run each text source with both Qwen editors (0.5B and 3B), using 16 paired runs per combination. Each run has 32 training examples, 32 examples per validation batch and 256 independent test examples. All schedules get 16 proposals. Direct fit both trains and selects on the fixed validation batch. We test each schedule with aggregate results and with examples of validation errors. For the gain share we use the final direct-fit score for the same editor and type of feedback.

\begin{table}[H]
\centering
\small
\begin{tabular}{llrrrrrr}
\toprule
& & \multicolumn{2}{c}{Share of direct-fit gain (\%)} & \multicolumn{3}{c}{Test accuracy (\%)} \\
\cmidrule(lr){3-4}\cmidrule(lr){5-7}
Text source & Editor & Fixed & Fresh & Fixed & Fresh & Direct \\
\midrule
Generated & 0.5B & 35.6 & 36.7 & 68.70 & 70.90 & 62.35 \\
Generated & 3B   & 39.7 & 38.2 & 71.39 & 72.34 & 60.45 \\
Template  & 0.5B & 15.7 & 7.7  & 35.11 & 35.45 & 36.91 \\
Template  & 3B   & 16.6 & 9.5  & 35.86 & 36.79 & 37.89 \\
\bottomrule
\end{tabular}
\caption{Text classification after 16 proposals with aggregate validation feedback. Qwen proposes edits to classifiers of generated or template-based requests. Fixed and fresh train on \(T\) and select on the same batch or on new batches. Direct trains and selects on the fixed batch. The gain share divides the improvement on the fixed batch by the gain from direct fit. Test accuracy uses the independent test set.}
\label{tab:qwen-matched}
\end{table}

On generated requests, the 3B editor with aggregate feedback recovers 37.1\% of the direct-fit gain with fixed batches and 34.8\% with fresh batches by round eight. At round 16, their scores on the fixed batch are 68.55\% and 67.77\%. Direct fit scores 100\% on that batch and 60.45\% on the independent test. Fresh validation improves test accuracy over fixed validation by 0.95 points (approximate paired 95\% \(t\)-interval from \(-1.01\) to \(2.91\), conditional on this corpus). With examples of errors, the test scores are 70.85\% for fixed, 71.41\% for fresh and 61.57\% for direct fit.

In a separate template experiment, the 0.5B editor gets 24 rounds and we run 24 paired trials per set size. With 64 training and validation examples and aggregate feedback, the fixed and fresh searches recover 21.3\% and 16.6\% of the direct-fit gain. Their test accuracies are 47.35\% and 47.20\%, and direct fit scores 47.88\%. With 128 examples the gain shares are 34.1\% and 32.0\%, and the test scores are 62.07\%, 62.91\% and 61.49\% for fixed, fresh and direct fit. When the editor sees examples of its errors, the gain shares for fixed and fresh are 21.7\% and 17.7\% at size 64 and 33.9\% and 30.8\% at size 128. The test differences are about one point or less.

\subsection{Qwen and random proposals from the same menu}
\label{app:qwen-proposer}
We repeat the BANKING77 and AG News comparison with Qwen and random proposals, using fixed and fresh synthetic batches with each proposer. We reuse the validation batches from the earlier experiment. In each of 32 paired runs per task, all four searches share the train set, starting classifier and budget of 32 rounds.

Both proposers use the same menu. Qwen2.5-3B-Instruct sees the task, the current classifier settings and its last eight comparisons. For each comparison we show the proposed settings and the net change in correct predictions out of 12. We take the menu letter with the highest next-token score.

After selection, we score the saved models on the first synthetic batch, the separate synthetic test set and the independent real test set. We reuse the real test examples on BANKING77. For AG News we draw 200 official test examples per class after excluding the two earlier evaluation samples.

\begin{figure}[H]
\centering
\input{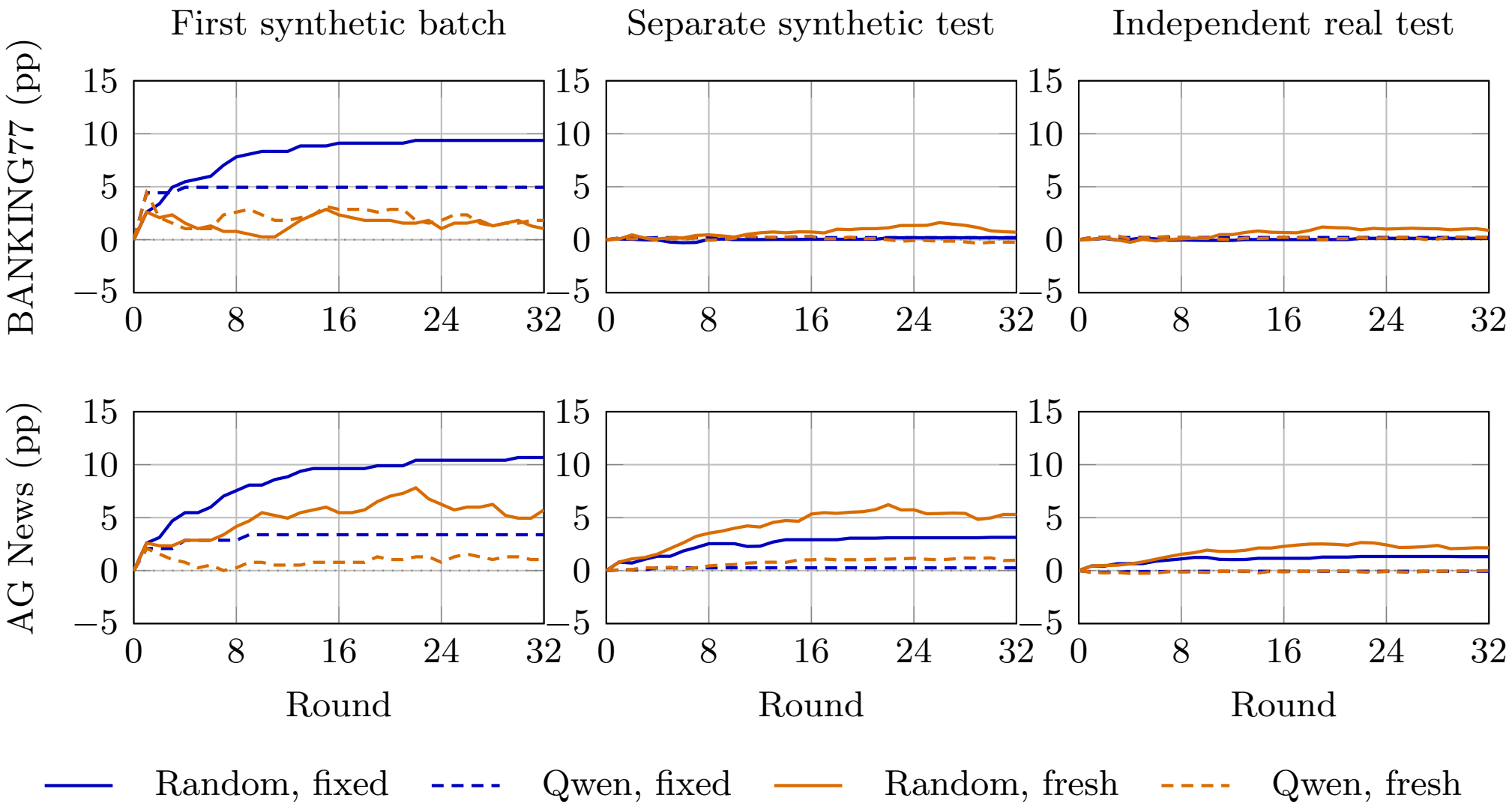}
\caption{Accuracy changes from the shared starting model, over 32 paired runs per task. Fixed reuses the first synthetic batch. Fresh uses a new synthetic batch each round. The column headings name the sets used to score all four searches. Changes are in percentage points (pp).}
\label{fig:qwen-proposer}
\end{figure}

\begin{table}[H]
\centering
\small
\begin{tabular}{llrrr}
\toprule
Task & Validation & First batch (pp) & Synthetic test (pp) & Real test (pp) \\
\midrule
BANKING77 & Fixed & \(-4.43\) [\(-6.44\), \(-2.41\)] & \(+0.01\) [\(-0.73\), \(0.75\)] & \(+0.08\) [\(-0.37\), \(0.53\)] \\
BANKING77 & Fresh & \(+0.78\) [\(-2.31\), \(3.87\)] & \(-0.95\) [\(-2.11\), \(0.21\)] & \(-0.69\) [\(-1.41\), \(0.03\)] \\
AG News & Fixed & \(-7.29\) [\(-10.77\), \(-3.82\)] & \(-2.88\) [\(-4.53\), \(-1.23\)] & \(-1.38\) [\(-2.12\), \(-0.64\)] \\
AG News & Fresh & \(-4.69\) [\(-8.86\), \(-0.51\)] & \(-4.32\) [\(-5.70\), \(-2.95\)] & \(-2.14\) [\(-2.73\), \(-1.55\)] \\
\bottomrule
\end{tabular}
\caption{Round-32 accuracy with Qwen proposals minus accuracy with random proposals. Both models are scored on the shared first batch and on separate synthetic and real test sets. Values are in percentage points (pp) with pointwise paired 95\% \(t\)-intervals.}
\label{tab:qwen-proposer}
\end{table}

With fixed validation, Qwen improves the first-batch score less than random proposals on both tasks. After eight rounds it trails by 2.86 points on BANKING77 and 4.69 on AG News. On the fixed searches, it tries 2.56 and 4.22 distinct configurations on average, compared with 10.25 and 10.28 for random proposals. With fresh batches, Qwen also tries fewer configurations.

Replacing random proposals with Qwen reduces the synthetic gap more with fixed batches than with fresh ones. The difference is 6.17 points on BANKING77 (paired 95\% interval from 2.86 to 9.48) and 4.05 on AG News (0.10 to 8.00). On the independent real test, the intervals for the effect of replacing the proposer include zero on BANKING77, and accuracy falls on AG News under both validation schedules. Here, the smaller gap comes together with fewer distinct configurations tried. An agent that can design new experiments may behave differently.

\end{document}